\pdfoutput=1
\documentclass[10pt,twocolumn,letterpaper]{article}
\usepackage[pagenumbers]{cvpr}
\usepackage[T1]{fontenc}
\usepackage{adjustbox,colortbl,array,graphicx}
\usepackage{placeins}
\usepackage{multirow,multicol}
\definecolor{cvprblue}{rgb}{0.21,0.49,0.74}
\usepackage{amssymb}
\definecolor{wrongred}{rgb}{0.75,0.1,0.1}\definecolor{rightgreen}{rgb}{0.05,0.5,0.15}
\usepackage[pagebackref,breaklinks,colorlinks,allcolors=cvprblue]{hyperref}
\def\confName{CVPR}
\def\confYear{2027}

\title{TICK: Self-Grounding from Unlabeled Videos for Open-World Activity Recognition}
\author{Shanmukha Vellamcheti \qquad Sathyanarayanan N. Aakur\\
Department of Computer Science and Software Engineering, Auburn University, Auburn, AL, USA\\
{\tt\small \{szv0080, san0028\}@auburn.edu}}
\makeatletter
\let\originalmaketitle\@maketitle
\def\@maketitle{\originalmaketitle
\begin{minipage}{\textwidth}
\centering
\includegraphics[width=\textwidth]{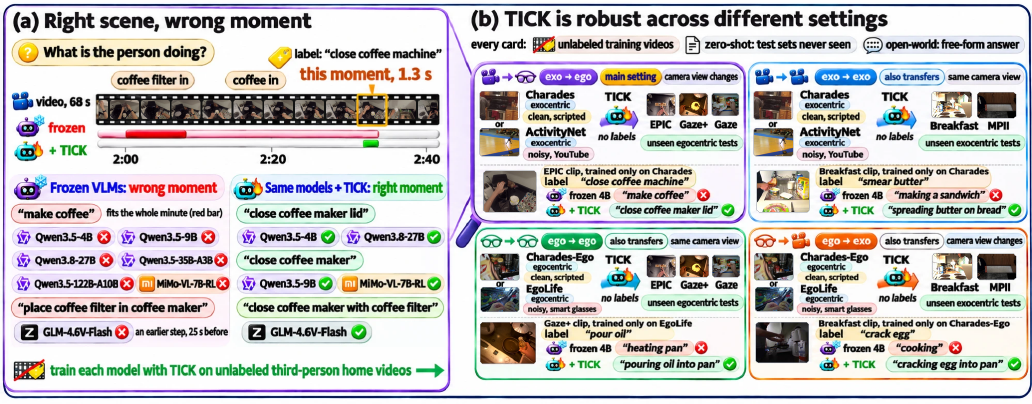}
\captionof{figure}{\textbf{Right scene, wrong moment.} (a) Seven frozen VLMs miss the queried action; all five TICK-adapted backbones identify it after training on unlabeled exocentric video. (b) The same recipe extends from the main exocentric-to-egocentric setting to the other three transfer directions, using clean or noisy unlabeled sources. Each source trains a separate model; test datasets remain unseen.}
\label{fig:teaser}
\end{minipage}\vspace{12pt}}
\makeatother
\begin{document}
\maketitle
\begin{abstract}

Open-world activity recognition requires identifying actions without relying on predefined candidate vocabularies. Although vision-language models (VLMs) can generate unrestricted activity descriptions, their predictions often reflect the broader scene or temporally adjacent events rather than the observed action. We introduce TICK (Telling Instants apart by Contrasting their Kin), a label-free reinforcement learning framework that learns activity recognition from unlabeled videos. TICK contrasts the support for generated hypotheses across moments of the same video. \textit{Focusing} uses conditional likelihood and \textit{Sharpening} uses contextual verification, both scored by a frozen copy of the model without external teachers. The resulting policy produces a single free-form prediction without additional inference-time computation. Trained on unlabeled exocentric video, TICK transfers zero-shot to three unseen egocentric datasets across five backbones from three model families (Qwen, GLM and MiMo), enabling a 4B model to outperform frozen models up to 122B. The same recipe also supports zero-shot exocentric-to-exocentric, egocentric-to-egocentric and egocentric-to-exocentric recognition from clean and noisy sources. It does so from both clean, scripted sources (Charades, Charades-Ego) and noisier, in-the-wild sources (ActivityNet, EgoLife), improving three egocentric datasets (EPIC-KITCHENS-100, GTEA Gaze, GTEA Gaze+) and two exocentric datasets (Breakfast, MPII Cooking 2). None of the test datasets contributes training videos or labels. TICK also reduces wrong-moment predictions from 26.6\% to 19.0\% and transfers to other recognition protocols and temporal-understanding benchmarks, with gains of up to 5.6 points on temporal tasks while preserving general multimodal capabilities. These results show that unlabeled video can teach VLMs to recognize specific actions without a label bank.
\end{abstract}

\section{Introduction}
Recognizing human activities in unconstrained environments requires identifying actions and object interactions beyond predefined category vocabularies. Recent advances in vision-language models (VLMs)~\cite{wang2021actionclip,bai2025qwen3,gemini3pro2026,openai2026gpt6} have enabled such recognition, but the degree of openness varies across formulations. Prior work~\cite{probres} distinguishes known-set recognition (L0), compositional generalization over known concepts (L1), domain-specific open-world recognition (L2), and fully open-world recognition (L3). We focus on L3, where domains, atomic concepts, and compositions are unconstrained and models generate activity hypotheses without predefined candidates. Recognition must accommodate linguistic variation while preserving action and object semantics: \textit{put cup} and \textit{place mug} may describe the same interaction, whereas \textit{pick up cup} denotes a different action. This distinction matters for downstream systems~\cite{guo2024uncertainty,wang2023pdpp,chen2025craft} that depend on what was done and to which object.

Existing approaches often construct or expand candidate hypothesis spaces and search for explanations consistent with visual observations~\cite{probres,kundu2024discovering,aakur2019generating,aakur2022knowledge,dai2024gpt4ego,gesualdi2026egoafford}. VLMs instead allow unrestricted generation, but plausible descriptions need not be visually grounded. Related failures arise in spatial reasoning, where locally accurate answers can describe mutually inconsistent scene states~\cite{cvtbench}. Recent work explores label-free temporal grounding through generated query--moment pairs and reinforcement learning~\cite{jung2026evogroundselfevolvingvideoagents}, alongside studies of visual reasoning and brief-event recognition~\cite{liu2026moment,chakraborty2026not}. However, localizing a given hypothesis differs from generating the correct activity directly. Pretrained VLMs frequently describe a broader activity or an adjacent action rather than the queried moment: \textit{making coffee} instead of \textit{closing a coffee machine}. Such predictions are contextually plausible but visually imprecise, suggesting a mismatch between the hypotheses favored during open-ended generation and those supported by moment-specific visual evidence. Figure~\ref{fig:teaser} illustrates this mismatch across frozen models of substantially different sizes.

We investigate whether this mismatch can be mitigated by improving the VLM's grounding capability rather than introducing additional hypothesis search or verification at inference time. Our key insight is that a pretrained VLM may distinguish the visual support for an activity hypothesis across observations even when it fails to generate the appropriate description directly. We turn this capability into supervision: a hypothesis should receive stronger support from its own moment than from other moments of the same video. Unlike self-consistency methods that aggregate or select generations at inference~\cite{wang2022self,chou2026test,han2025self}, we use competing hypotheses only during training.

We introduce TICK (Telling Instants apart by Contrasting their Kin), a label-free framework that learns from the relative compatibility of its own hypotheses with different video moments. \textit{Focusing} transfers the frozen model's generation-based discrimination into the policy, while \textit{Sharpening} refines the correspondence between proposed actions and their temporal realization through contextual verification. Both stages use the same frozen VLM to provide group-relative reinforcement signals without activity annotations or external teachers. The trained policy generates one free-form description without test-time critics or reranking.

Trained only on unlabeled exocentric video, TICK transfers zero-shot to three egocentric datasets and improves all five backbones from three model families. TICK-trained Qwen3.5-4B~\cite{qwen35models2026} surpasses frozen models up to 122B on semantic recognition metrics and improves official EPIC-KITCHENS~\cite{damen2022rescaling,damen2020epic} action and noun accuracy by 7.9 and 10.0 points, respectively. Beyond this main setting, the unchanged recipe supports the other three transfer directions. Separate models trained on clean, scripted sources (Charades, Charades-Ego) or noisy, in-the-wild sources (ActivityNet, EgoLife) improve AND accuracy in all 20 source--dataset combinations. These gains extend to other recognition protocols and temporal-understanding tasks while preserving evaluated general capabilities.

Our \textbf{contributions} are threefold: (i) We introduce TICK, a label-free, two-stage reinforcement learning framework that learns to generate moment-grounded activity hypotheses through temporal contrasts, without activity annotations, predefined action vocabularies, or additional inference-time search. (ii) We demonstrate that pretrained VLMs possess latent capabilities for assessing the visual support of activity hypotheses, which can be exploited through complementary generation and verification signals to improve their own open-ended recognition performance. (iii) We demonstrate zero-shot transfer from unlabeled exocentric video to three egocentric benchmarks across five backbones from three model families, where a 4B model outperforms frozen models up to 122B. The same recipe extends to the other three transfer directions from clean and noisy sources, with gains extending to other recognition protocols and temporal tasks while preserving general capabilities.

\suppressfloats[t]
\begin{figure*}[t]\centering
\includegraphics[width=\textwidth]{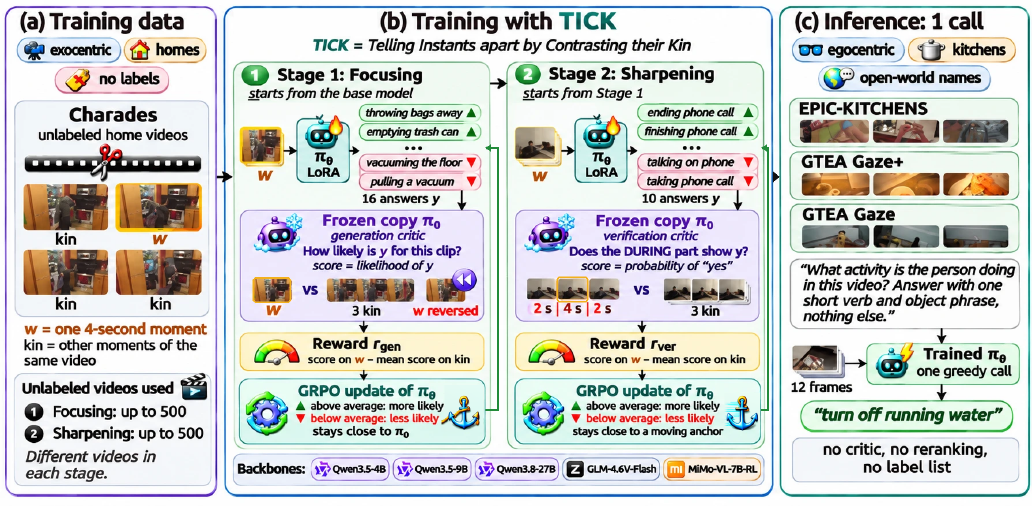}
\caption{\textbf{TICK overview.} The main setting transfers from exocentric Charades videos to egocentric kitchen activities; the same procedure applies to the other transfer settings. (a) A target moment and its kin are sampled from the same unlabeled video. (b) A frozen model provides generation and verification contrasts for successive \textit{Focusing} and \textit{Sharpening} stages. Exact rewards are defined in Eqs.~\eqref{eq:gen_reward} and~\eqref{eq:ver_reward}. (c) The adapted model generates one free-form answer without candidate labels, critics or reranking.}
\label{fig:method}
\end{figure*}

\section{Related Work}

\noindent\textbf{Open-World Activity Recognition.}
Video activity recognition~\cite{sigurdsson2016hollywood} has traditionally relied on predefined action vocabularies, with vision-language models progressively enabling recognition beyond fixed training categories. Contrastive video-language approaches such as ActionCLIP~\cite{wang2021actionclip} and X-CLIP~\cite{ni2022expanding} support recognition through text-based class representations, while EgoVLP~\cite{lin2022egocentric}, EgoVLPv2~\cite{pramanick2023egovlpv2}, LaViLa~\cite{zhao2023learning}, LEGO~\cite{lai2024lego}, and HierVL~\cite{ashutosh2023hiervl} learn transferable video-language representations for egocentric understanding. Subsequent work, including Opening the Vocabulary of Egocentric Actions~\cite{chatterjee2023opening}, extends recognition toward novel action descriptions. However, unrestricted open-world recognition remains distinct from matching videos against a supplied vocabulary. ProbRes~\cite{probres} formalizes increasingly open recognition settings, culminating in L3, where both activity concepts and their linguistic descriptions are unconstrained. Approaches such as ALGO~\cite{kundu2024discovering} and KGL~\cite{aakur2022knowledge,aakur2019generating} address open-world recognition through hypothesis construction, expansion, or evaluation. Related work extends open-world prediction to visual relationships by grounding language-generated scene-graph hypotheses in images~\cite{hgr}. In contrast, TICK targets direct L3 generation: rather than constructing or searching a candidate space at inference, it trains the VLM to generate more visually grounded activity hypotheses in a single pass.

\noindent\textbf{Exocentric--Egocentric Transfer.}
Exocentric videos provide a source of supervision for egocentric understanding, but differences in viewpoint and interaction visibility complicate transfer. Ego-Exo~\cite{egoexo} incorporates egocentric signals into exocentric video pretraining through knowledge distillation. EMBED~\cite{embed} adapts exocentric video-language data by emphasizing hand-object interactions and transforming narration styles for egocentric representation learning. TICK targets open-world activity generation using only unlabeled video, without paired viewpoints or supplied narrations. Temporal contrasts provide supervision within each video, supporting exocentric-to-egocentric recognition and extending to other viewpoint combinations.

\noindent\textbf{Temporal Grounding in Video-Language Models.}
Accurate activity recognition requires identifying the temporal evidence supporting an action, rather than relying on broader scene context~\cite{lin2023univtg,zhang2026timelens,9157165}. Moment-Video~\cite{liu2026moment} highlights the difficulty of recognizing brief, visually decisive events, while Not Another Text Benchmark~\cite{chakraborty2026not} exposes limitations in video models' visual reasoning beyond text-based evaluations. Temporal grounding methods such as EvoGround~\cite{jung2026evogroundselfevolvingvideoagents} and Video-OPD~\cite{li2026videoopd} improve the alignment between natural-language queries and video intervals, including through reinforcement learning and self-supervision. However, locating the interval corresponding to a supplied description differs from generating the correct description of an observed interval. TICK addresses the latter: rather than predicting event boundaries or localizing a given query, it uses comparisons across temporal moments to supervise activity hypothesis generation. Temporal context is therefore a source of training feedback, not an additional inference-time localization mechanism.

\noindent\textbf{Self-Supervised Reinforcement Learning for Video Understanding.}
Self-consistency and model-generated supervision have demonstrated that language models can leverage their own predictions to improve reasoning without relying exclusively on external annotations~\cite{wang2022self,han2025self,wang2023scott,liang_2026_consistrm}. Recent approaches extend reinforcement learning to video understanding, using verifiable rewards, temporal consistency, or self-generated feedback to improve video reasoning and temporal awareness, including Video-R1~\cite{feng2025videor1}, TGPO~\cite{xu2026incentivizing}, EvoGround~\cite{jung2026evogroundselfevolvingvideoagents}, and ViSS-R1~\cite{fang2026vissr1}. TICK builds on this direction but targets unrestricted activity generation through two complementary signals from the same frozen VLM: conditional generation likelihood and contextual hypothesis verification.

\section{TICK: Self-Grounding with Kin Contrast}

\noindent\textbf{Problem Formulation.}
We consider open-world activity recognition in the unconstrained hypothesis setting (L3)~\cite{probres}, where the objective is to identify the activity occurring within a given video segment without access to a predefined action vocabulary or candidate hypotheses. Let $V{=}\{I_t\}_{t=1}^{T}$ denote a video comprising $T$ frames, and let $w{=}V_{[t_s:t_e]}$ denote a temporal segment of interest. Given $w$, a vision-language model parameterized by $\theta$ generates a free-form activity hypothesis $y{\in}\mathcal{Y}$ according to $\pi_\theta(y\mid w)$, where $\mathcal{Y}$ is the unrestricted space of natural-language activity descriptions. A valid hypothesis should identify the action and interacting objects supported by the observed segment, while remaining invariant to semantically equivalent expressions. 
The central challenge is to favor hypotheses grounded in the queried moment rather than descriptions that are merely plausible within the broader video context. Let $S(y,w)$ denote the visual support for hypothesis $y$ at moment $w$, and let $\mathcal{K}(w)$ contain alternative moments $w'$ from the same video. We seek to maximize the expected discriminative support of generated hypotheses:
\begin{equation}
\max_{\theta}\;
\mathbb{E}_{w,y}\left[
S(y,w)-\mathcal{A}_{w'\in\mathcal{K}(w)}S(y,w')
\right],
\label{eq:grounding_objective}
\end{equation}
where $w$ is sampled from unlabeled videos $\mathcal{D}_u$, $y\sim\pi_\theta(\cdot\mid w)$, and $\mathcal{A}$ aggregates support across alternative moments. The training videos need not share the viewpoint or domain of the test videos, allowing zero-shot transfer of the learned open-world recognition policy.

\noindent\textbf{Temporal Contrast Construction.}
To instantiate this objective without activity annotations, we construct temporal contrasts directly from unlabeled videos. Each eligible video is divided into four equal temporal intervals, from which we randomly sample one non-overlapping 4-second window. For a target window $w$, the remaining three form its temporal kin $\mathcal{K}(w)$. These windows share the broader video context while providing alternative observations against which the same generated hypothesis can be evaluated. TICK (illustrated in Figure~\ref{fig:method}) then uses a frozen copy $\pi_0$ of the pretrained VLM to estimate hypothesis support, replacing the abstract $S$ with two complementary measures: conditional generation likelihood and contextual verification. The resulting rewards optimize the trainable policy $\pi_\theta$ through successive \textit{Focusing} and \textit{Sharpening} stages.

\subsection{Focusing: Generation-Based Self-Grounding}
\label{sec:focusing}

The first stage of TICK exploits the distinction between a VLM's ability to assess the compatibility of an activity hypothesis with visual evidence and its tendency to generate broadly plausible descriptions. Although a pretrained VLM may favor scene-level activities during open-ended generation, its conditional likelihood can still distinguish whether a particular hypothesis is more appropriate for one moment than for others. We exploit this capability to learn a generation policy that favors moment-specific descriptions.

\noindent\textbf{Generation-based temporal contrast.}
Given a target moment $w$, the trainable policy $\pi_\theta$ samples $G$ free-form activity hypotheses $\{y_i\}_{i=1}^{G}$. A \textit{frozen copy} of the pretrained VLM, $\pi_0$, evaluates each hypothesis through its conditional log-likelihood,
\begin{equation}
s_{\mathrm{gen}}(y,w) =\sum_{t=1}^{|y|} \log\pi_0(y_t\mid y_{<t},w),
\label{eq:gen_score}
\end{equation}
where the likelihood is accumulated over the answer tokens without length normalization. For each hypothesis, we evaluate the same description against the target moment, its temporal kin $\mathcal{K}(w)$, and a temporally reversed version $\overleftarrow{w}$ of the target. This comparison captures whether the hypothesis is specifically supported by the target observation rather than being generally plausible across the video.

Since unlabeled videos may contain repeated or overlapping activities, the highest-scoring negative is excluded to avoid penalizing a valid hypothesis that also describes another moment. Let
$\mathcal{N}(y,w){=} \{s_{\mathrm{gen}}(y,w'){:}w'{\in}\mathcal{K}(w)\} \cup\{s_{\mathrm{gen}}(y,\overleftarrow{w})\}$
denote the negative scores, and let $\widetilde{\mathcal{N}}(y,w)$ contain the three remaining scores after removing the maximum. We define the generation contrast reward as
\begin{equation}
r_{\mathrm{gen}}(y,w)= \operatorname{clip}\left(s_{\mathrm{gen}}(y,w)- \operatorname{LME}(\widetilde{\mathcal{N}}(y,w)), -2,4\right)
\label{eq:gen_reward}
\end{equation}
where $\operatorname{LME}(\{a_j\}_{j=1}^{n})=\log\big(\frac{1}{n}\sum_j e^{a_j}\big)$ is the log-mean-exp operator. Unlike absolute generation likelihood, this reward favors descriptions whose support is concentrated on the target moment, suppressing generic hypotheses that remain plausible across multiple observations.

\noindent\textbf{Grounding and hypothesis consistency.}
We incorporate two additional constraints to discourage uninformative generations. A form constraint assigns a reward of $-3$ to hypotheses that are not 2--5 words beginning with a verb. A visual-dependence penalty subtracts $2$ when the current policy assigns no higher likelihood to a hypothesis under the actual frames than under gray frames, with these scores detached from gradient computation. Together, these constraints discourage overly broad descriptions and hypotheses that can be generated without visual evidence. 
To account for ambiguous windows, we further weight each candidate group according to agreement among its generated verbs. Let $c$ denote the frequency of the most common verb among the $G$ hypotheses. The group weight is $\omega{=}\operatorname{clip}(2c/G,0.25,1)$, which reduces the contribution of groups with highly divergent action predictions without excluding them entirely.

\noindent\textbf{Policy optimization.} For each group, the contrastive rewards are normalized to obtain relative advantages,
\begin{equation}
\widetilde{A}_i=\omega\frac{r_i-\mu_r}{\sigma_r+\epsilon},
\label{eq:focusing_advantage}
\end{equation}
where $\mu_r$ and $\sigma_r$ are the mean and standard deviation of the group's rewards, including the additional constraints. We optimize $\pi_\theta$ using group-relative policy optimization (GRPO)~\cite{grpo}, with a KL regularizer toward the frozen pretrained policy $\pi_0$. This reinforces hypotheses receiving stronger moment-specific support relative to competing generations, transferring the pretrained model's latent temporal discrimination into open-ended generation.
\subsection{Sharpening: Contextual Verification}
\label{sec:sharpening}

While \textit{Focusing} encourages hypotheses that distinguish the queried moment from its temporal alternatives, generation likelihood does not necessarily establish whether the hypothesized action actually occurs. In particular, predictions may identify the correct objects or broader interaction while confusing temporally adjacent actions. We therefore introduce \textit{Sharpening}, which refines the learned policy through explicit verification against contextual visual evidence.

\noindent\textbf{Contextual hypothesis verification.}
Starting from the \textit{Focusing} policy, $\pi_\theta$ samples $G$ free-form hypotheses for each target moment $w$. Unlike the generation critic, the verification critic evaluates whether each hypothesis is supported by the observed activity. The frozen model $\pi_0$ receives the target moment together with 2 seconds of preceding and succeeding context, denoted $\bar{w}$, and is asked: ``Does the DURING segment show the person [hypothesis]?'' The policy observes only $w$, while the critic uses this extended temporal context. We compute the verification score as
\begin{equation}
s_{\mathrm{ver}}(y,w)=
\sigma\!\left(
\ell_{\mathrm{Yes}}(y,\bar{w}) - \ell_{\mathrm{No}}(y,\bar{w})
\right),
\label{eq:ver_score}
\end{equation}
where $\ell_{\mathrm{Yes}}$ and $\ell_{\mathrm{No}}$ are the frozen model's next-token log-probabilities, and $\sigma$ denotes the sigmoid function. Each alternative moment $w'\in\mathcal{K}(w)$ is evaluated with its own surrounding context.

\noindent\textbf{Verification-based temporal contrast.}
A hypothesis may be plausible for the broader video without describing the queried moment. We therefore measure its relative verification support rather than relying on its absolute score:
\begin{equation}
r_{\mathrm{ver}}(y,w)=s_{\mathrm{ver}}(y,w)-\frac{1}{|\mathcal{K}(w)|}\sum_{w'\in\mathcal{K}(w)}s_{\mathrm{ver}}(y,w').
\label{eq:ver_reward}
\end{equation}
This reward favors hypotheses whose visual support is concentrated on the target moment. For instance, ``preparing food'' may receive high verification scores across multiple moments and consequently little contrastive reward, whereas ``placing lid on pan'' is rewarded when the corresponding interaction is specific to the queried interval.

\noindent\textbf{Policy refinement.}
The verification rewards are normalized within each group to obtain relative advantages, following Eq.~\ref{eq:focusing_advantage} with $\omega=1$. The verb-first, 2--5-word form constraint is retained, while the gray-frame penalty is omitted. We optimize the policy using GRPO, initialized from the \textit{Focusing} checkpoint, with a periodically updated KL reference that begins at the \textit{Focusing} policy. The verification critic $\pi_0$ remains frozen throughout training. \textit{Sharpening} thus incorporates contextual verification into the generation policy without requiring additional visual context, hypothesis evaluation, or candidate selection at inference time.

\begin{table*}[t]\centering\footnotesize\setlength{\tabcolsep}{3pt}
\begin{adjustbox}{max width=\linewidth}\begin{tabular}{l|cccccccc|ccccc|ccccc}\toprule
 & \multicolumn{8}{c|}{EPIC} & \multicolumn{5}{c|}{Gaze} & \multicolumn{5}{c}{Gaze+} \\
Model & PEDANTS & NLI & WUPS & UR9B & AND & Verb@1 & Noun@1 & Action@1 & PEDANTS & NLI & WUPS & UR9B & AND & PEDANTS & NLI & WUPS & UR9B & AND \\\midrule
\rowcolor{gray!18}\multicolumn{19}{l}{\textbf{ProbRes}}\\
ProbRes (LaViLa, L3) & -- & -- & 32.6 & -- & -- & -- & -- & -- & -- & -- & 47.7 & -- & -- & -- & -- & 45.7 & -- & -- \\
\midrule\rowcolor{gray!18}\multicolumn{19}{l}{\textbf{Frozen, larger models}}\\
Qwen3.5-35B-A3B & 54.4 & 37.6 & 56.1 & 48.4 & 30.5 & 42.2 & 42.5 & 25.5 & 67.5 & 36.7 & 60.5 & 42.5 & 32.6 & 65.9 & 39.7 & 63.6 & 57.4 & 33.7 \\
Qwen3.5-122B-A10B & 49.6 & 32.2 & 54.2 & 44.2 & 26.1 & 37.0 & 37.9 & 22.1 & 61.0 & 36.1 & 59.0 & 43.5 & 31.2 & 62.5 & 36.7 & 61.7 & 56.6 & 31.5 \\
\midrule\rowcolor{gray!18}\multicolumn{19}{l}{\textbf{Frozen base and + Ours}}\\
Qwen3.5-4B & 44.1 & 29.2 & 51.2 & 43.1 & 22.9 & 36.9 & 34.3 & 20.2 & 57.5 & 39.2 & 58.4 & 40.3 & 33.1 & 55.7 & 34.2 & 57.5 & 53.7 & 28.9 \\
\quad + Ours & 53.0 & 45.8 & 53.9 & 56.7 & 35.5 & \textbf{49.2} & 44.3 & 28.1 & 73.9 & 52.1 & \textbf{69.2} & 56.7 & 48.6 & 65.7 & 50.1 & 64.1 & 62.1 & 41.5 \\
\quad {\scriptsize $\Delta$} & {\scriptsize\textcolor{green!50!black}{+8.9}} & {\scriptsize\textcolor{green!50!black}{+16.6}} & {\scriptsize\textcolor{green!50!black}{+2.7}} & {\scriptsize\textcolor{green!50!black}{+13.6}} & {\scriptsize\textcolor{green!50!black}{+12.6}} & {\scriptsize\textcolor{green!50!black}{+12.3}} & {\scriptsize\textcolor{green!50!black}{+10.0}} & {\scriptsize\textcolor{green!50!black}{+7.9}} & {\scriptsize\textcolor{green!50!black}{+16.4}} & {\scriptsize\textcolor{green!50!black}{+12.9}} & {\scriptsize\textcolor{green!50!black}{+10.8}} & {\scriptsize\textcolor{green!50!black}{+16.4}} & {\scriptsize\textcolor{green!50!black}{+15.5}} & {\scriptsize\textcolor{green!50!black}{+10.0}} & {\scriptsize\textcolor{green!50!black}{+15.9}} & {\scriptsize\textcolor{green!50!black}{+6.6}} & {\scriptsize\textcolor{green!50!black}{+8.4}} & {\scriptsize\textcolor{green!50!black}{+12.6}} \\
\addlinespace[2pt]
Qwen3.5-9B & 51.1 & 32.5 & 55.5 & 45.1 & 26.5 & 40.5 & 38.5 & 23.5 & 58.6 & 35.8 & 58.6 & 43.1 & 30.3 & 60.0 & 34.1 & 61.0 & 53.5 & 29.7 \\
\quad + Ours & \textbf{59.5} & 44.5 & \textbf{59.6} & 55.8 & \textbf{36.7} & 48.0 & \textbf{46.7} & \textbf{29.7} & \textbf{74.1} & \textbf{56.4} & 68.7 & \textbf{63.4} & \textbf{52.3} & \textbf{67.1} & \textbf{50.8} & 65.3 & \textbf{62.7} & \textbf{42.3} \\
\quad {\scriptsize $\Delta$} & {\scriptsize\textcolor{green!50!black}{+8.4}} & {\scriptsize\textcolor{green!50!black}{+12.0}} & {\scriptsize\textcolor{green!50!black}{+4.1}} & {\scriptsize\textcolor{green!50!black}{+10.7}} & {\scriptsize\textcolor{green!50!black}{+10.2}} & {\scriptsize\textcolor{green!50!black}{+7.5}} & {\scriptsize\textcolor{green!50!black}{+8.2}} & {\scriptsize\textcolor{green!50!black}{+6.2}} & {\scriptsize\textcolor{green!50!black}{+15.5}} & {\scriptsize\textcolor{green!50!black}{+20.6}} & {\scriptsize\textcolor{green!50!black}{+10.1}} & {\scriptsize\textcolor{green!50!black}{+20.3}} & {\scriptsize\textcolor{green!50!black}{+22.0}} & {\scriptsize\textcolor{green!50!black}{+7.1}} & {\scriptsize\textcolor{green!50!black}{+16.7}} & {\scriptsize\textcolor{green!50!black}{+4.3}} & {\scriptsize\textcolor{green!50!black}{+9.2}} & {\scriptsize\textcolor{green!50!black}{+12.6}} \\
\addlinespace[2pt]
Qwen3.8-27B & 51.4 & 35.4 & 54.6 & 47.7 & 28.1 & 38.4 & 39.1 & 22.1 & 53.5 & 36.7 & 58.8 & 45.2 & 34.3 & 61.1 & 40.6 & 62.6 & 56.1 & 34.1 \\
\quad + Ours & 52.5 & \textbf{46.9} & 52.7 & \textbf{57.2} & \textbf{36.7} & 43.2 & 42.8 & 24.3 & 69.0 & 53.4 & 64.7 & 59.0 & 50.2 & 64.2 & 49.2 & 65.3 & 61.2 & 41.3 \\
\quad {\scriptsize $\Delta$} & {\scriptsize\textcolor{green!50!black}{+1.1}} & {\scriptsize\textcolor{green!50!black}{+11.5}} & {\scriptsize\textcolor{red!75!black}{$-$1.9}} & {\scriptsize\textcolor{green!50!black}{+9.5}} & {\scriptsize\textcolor{green!50!black}{+8.6}} & {\scriptsize\textcolor{green!50!black}{+4.8}} & {\scriptsize\textcolor{green!50!black}{+3.7}} & {\scriptsize\textcolor{green!50!black}{+2.2}} & {\scriptsize\textcolor{green!50!black}{+15.5}} & {\scriptsize\textcolor{green!50!black}{+16.7}} & {\scriptsize\textcolor{green!50!black}{+5.9}} & {\scriptsize\textcolor{green!50!black}{+13.8}} & {\scriptsize\textcolor{green!50!black}{+15.9}} & {\scriptsize\textcolor{green!50!black}{+3.1}} & {\scriptsize\textcolor{green!50!black}{+8.6}} & {\scriptsize\textcolor{green!50!black}{+2.7}} & {\scriptsize\textcolor{green!50!black}{+5.1}} & {\scriptsize\textcolor{green!50!black}{+7.2}} \\
\addlinespace[2pt]
MiMo-VL-7B-RL & 38.1 & 22.4 & 47.3 & 33.7 & 17.0 & 28.7 & 28.1 & 14.7 & 45.7 & 27.6 & 51.3 & 31.2 & 23.1 & 54.2 & 29.2 & 56.4 & 47.6 & 23.4 \\
\quad + Ours & 46.9 & 33.3 & 51.9 & 45.7 & 25.6 & 37.1 & 35.9 & 19.2 & 48.0 & 36.2 & 57.7 & 41.6 & 32.1 & 60.0 & 39.2 & 63.6 & 57.4 & 32.3 \\
\quad {\scriptsize $\Delta$} & {\scriptsize\textcolor{green!50!black}{+8.8}} & {\scriptsize\textcolor{green!50!black}{+10.9}} & {\scriptsize\textcolor{green!50!black}{+4.6}} & {\scriptsize\textcolor{green!50!black}{+12.0}} & {\scriptsize\textcolor{green!50!black}{+8.6}} & {\scriptsize\textcolor{green!50!black}{+8.4}} & {\scriptsize\textcolor{green!50!black}{+7.8}} & {\scriptsize\textcolor{green!50!black}{+4.5}} & {\scriptsize\textcolor{green!50!black}{+2.3}} & {\scriptsize\textcolor{green!50!black}{+8.6}} & {\scriptsize\textcolor{green!50!black}{+6.4}} & {\scriptsize\textcolor{green!50!black}{+10.4}} & {\scriptsize\textcolor{green!50!black}{+9.0}} & {\scriptsize\textcolor{green!50!black}{+5.8}} & {\scriptsize\textcolor{green!50!black}{+10.0}} & {\scriptsize\textcolor{green!50!black}{+7.2}} & {\scriptsize\textcolor{green!50!black}{+9.8}} & {\scriptsize\textcolor{green!50!black}{+8.9}} \\
\addlinespace[2pt]
GLM-4.6V-Flash & 46.5 & 26.9 & 52.4 & 38.7 & 21.4 & 34.4 & 33.8 & 18.0 & 47.0 & 25.7 & 52.1 & 36.4 & 23.2 & 56.7 & 29.9 & 60.4 & 50.6 & 25.2 \\
\quad + Ours & 54.5 & 32.6 & 56.3 & 41.6 & 25.4 & 36.3 & 34.9 & 18.2 & 65.5 & 38.9 & 62.2 & 41.4 & 35.2 & 64.9 & 41.8 & \textbf{66.9} & 54.1 & 33.6 \\
\quad {\scriptsize $\Delta$} & {\scriptsize\textcolor{green!50!black}{+8.0}} & {\scriptsize\textcolor{green!50!black}{+5.7}} & {\scriptsize\textcolor{green!50!black}{+3.9}} & {\scriptsize\textcolor{green!50!black}{+2.9}} & {\scriptsize\textcolor{green!50!black}{+4.0}} & {\scriptsize\textcolor{green!50!black}{+1.9}} & {\scriptsize\textcolor{green!50!black}{+1.1}} & {\scriptsize\textcolor{green!50!black}{+0.2}} & {\scriptsize\textcolor{green!50!black}{+18.5}} & {\scriptsize\textcolor{green!50!black}{+13.2}} & {\scriptsize\textcolor{green!50!black}{+10.1}} & {\scriptsize\textcolor{green!50!black}{+5.0}} & {\scriptsize\textcolor{green!50!black}{+12.0}} & {\scriptsize\textcolor{green!50!black}{+8.2}} & {\scriptsize\textcolor{green!50!black}{+11.9}} & {\scriptsize\textcolor{green!50!black}{+6.5}} & {\scriptsize\textcolor{green!50!black}{+3.5}} & {\scriptsize\textcolor{green!50!black}{+8.4}} \\
\bottomrule\end{tabular}\end{adjustbox}
\caption{\textbf{Zero-shot exocentric-to-egocentric open-world recognition.} Five backbones trained only on unlabeled Charades video, evaluated without candidate labels. AND denotes agreement among PEDANTS, NLI, and UR9B; $\Delta$ indicates improvement over the frozen backbone. WUPS is scaled by 100; best results are in bold.}\label{tab:main}\end{table*}

\subsection{Training and Inference}
\label{sec:training}

TICK sequentially optimizes the pretrained policy through \textit{Focusing} and \textit{Sharpening} on unlabeled video. At inference, it generates one free-form activity hypothesis through greedy decoding, without temporal kin, critics, candidate sampling, or reranking.

\noindent\textbf{Implementation Details.}
In the main exocentric-to-egocentric setting, we train TICK on unlabeled Charades videos~\cite{sigurdsson2016hollywood}, sampling four 4-second windows from temporally partitioned videos, with 12 uniformly sampled frames per window. Policy adaptation uses LoRA~\cite{hu2021lora} with rank 16 and scaling $\alpha=32$, while the original VLM remains frozen as the reward critic. \textit{Focusing} samples 16 hypotheses per window and uses generation-likelihood contrasts, a verb-consensus weight, and a gray-frame grounding penalty. \textit{Sharpening} samples 10 hypotheses per window, with the critic observing 24 frames spanning the target and its surrounding context. Both stages use GRPO with KL regularization; \textit{Sharpening} updates its KL reference every 30 steps. Qwen3.5-4B uses 50 \textit{Focusing} and 70 \textit{Sharpening} updates. We use AdamW with a constant learning rate of $2\times10^{-5}$, batches of 8 windows in \textit{Focusing} and 16 in \textit{Sharpening}, and KL coefficient 0.1. Rollouts use temperature 1.0 and a 24-token cap; gradients are clipped at 1.0. At inference, 12 uniformly sampled frames from each test segment are processed using greedy decoding. Additional training and optimization details are provided in Appendix~\ref{sec:s_train}.

\section{Experimental Evaluation}
\label{sec:experimental_setup}

\noindent\textbf{Training Data.}
Our main setting trains TICK on unlabeled exocentric videos from Charades~\cite{sigurdsson2016hollywood}, which contains 9,848 videos of scripted household activities. For Qwen3.5-4B, \textit{Focusing} uses 400 four-second moments from 100 videos, and \textit{Sharpening} uses 1,120 moments from 478 different videos, without activity labels, captions, or annotated boundaries. To test transfer beyond the main setting, we train a separate Qwen3.5-4B on each of three additional unlabeled sources using the same recipe, update counts and moment budget. Charades-Ego~\cite{sigurdsson2018charades} provides clean, scripted egocentric video; ActivityNet~\cite{caba2015activitynet} and EgoLife~\cite{yang2025egolife} provide noisy, in-the-wild exocentric and egocentric video, respectively. None of the test datasets contributes training videos or labels.

\noindent\textbf{Open-World Activity Recognition.}
We evaluate zero-shot open-world activity recognition (L3) on three egocentric datasets: EPIC-KITCHENS-100~\cite{damen2022rescaling,damen2020epic}, GTEA Gaze~\cite{li2013learning,fathi2012learning}, and GTEA Gaze+~\cite{li2013learning,fathi2012learning}. Using the benchmark annotations, we evaluate 9,668 EPIC segments, 113 GTEA Gaze windows, and 3,288 GTEA Gaze+ windows (Table~\ref{tab:main}). The extended transfer study adds two exocentric datasets: Breakfast~\cite{kuehne2014language}, with 8,449 segments from 503 recordings across its four splits, and the official MPII Cooking 2 test split~\cite{rohrbach2016recognizing}, with 2,081 segments from 42 sequences (Table~\ref{tab:robust}). Each model receives 12 uniformly sampled frames from the annotated segment and generates one free-form verb--object description without candidate labels or predefined activity vocabularies.

\noindent\textbf{Evaluation Metrics.}
Since semantically equivalent descriptions may differ lexically, we report complementary measures of recognition correctness. PEDANTS~\cite{li2024pedants} and UnifiedReward-2.0-9B (UR9B)~\cite{wang2025unified} measure semantic agreement with the reference description, with scores $\geq 0.5$ considered correct. NLI measures whether the generated answer entails the reference using DeBERTa-v3-large~\cite{he2020deberta,he2021debertav3}, while WUPS~\cite{wu1994verb} measures graded WordNet-based similarity~\cite{miller1995wordnet}. We additionally report AND, the proportion of predictions accepted by PEDANTS, NLI, and UR9B simultaneously. On EPIC, free-form predictions are also mapped to official verb and noun categories to compute Verb@1, Noun@1, and Action@1.

For PEDANTS, NLI and UR9B, we normalize predictions and references identically across models by removing punctuation, leading subjects, articles and aspect wrappers, and standardizing case and verb/noun forms.

\noindent\textbf{Baselines and Transfer Evaluation.}
We compare TICK against its corresponding frozen backbones across five VLMs: Qwen3.5-4B/9B~\cite{qwen35models2026}, Qwen3.8-27B~\cite{qwen38models2026}, MiMo-VL-7B-RL~\cite{yue2025mimo}, and GLM-4.6V-Flash~\cite{zai2025glm46vflash}, alongside larger frozen Qwen3.5-35B-A3B and 122B-A10B~\cite{qwen35models2026} models. We additionally report ProbRes~\cite{probres} L3 results under its published evaluation protocol. To assess transfer beyond unrestricted generation, we evaluate Qwen3.5-4B before and after TICK on established EPIC, ProbRes L1/L2, and TAG recognition protocols~\cite{dominguez2026tag}, as well as TempCompass~\cite{liu2024tempcompass}, MVBench~\cite{li2024mvbench}, TVBench~\cite{cores2024lost}, and AoTBench~\cite{xue2026seeing} temporal-understanding benchmarks. MMBench~\cite{liu2024mmbench}, POPE~\cite{li2023pope}, and MMLU~\cite{hendrycks2021mmlu} assess general capability retention. Each transfer experiment follows its respective benchmark's evaluation protocol.

\begin{table*}[t]\centering\footnotesize\setlength{\tabcolsep}{3.5pt}
\newcommand{\xv}[1]{\cellcolor{violet!10}#1}
\begin{adjustbox}{max width=\textwidth}\begin{tabular}{l|ccc|cc|cc|cc|cc|ccc|c}\toprule
 & \multicolumn{5}{c|}{Activity recognition (AND)} & \multicolumn{4}{c|}{Given vocabulary} & \multicolumn{6}{c}{Temporal benchmarks (accuracy)}\\
 & \multicolumn{3}{c|}{Ego test {\scriptsize(kitchens)}} & \multicolumn{2}{c|}{Exo test {\scriptsize(kitchens)}} & \multicolumn{2}{c|}{ProbRes} & \multicolumn{2}{c|}{TAG} & \multicolumn{2}{c|}{State change} & \multicolumn{3}{c|}{Motion} & Arrow of time\\
Unlabeled training source & EPIC & Gaze & Gaze+ & Breakfast & MPII & L1 & L2 & EPIC & EGTEA & TC & MVB & TC & MVB & TVB & AoT\\\midrule
Frozen Qwen3.5-4B & 22.9 & 33.1 & 28.9 & 19.1 & 16.0 & 63.4 & 53.4 & 20.9 & 46.4 & 71.3 & 62.8 & 57.3 & 50.0 & 75.9 & 57.7 \\
\midrule\rowcolor{gray!18}\multicolumn{16}{l}{\textbf{Clean data (scripted, curated)}}\\
Charades {\scriptsize(exo, homes)} & \xv{+12.6} & \xv{+15.5} & \xv{+12.6} & +6.8 & +4.2 & \xv{+4.3} & \xv{+3.6} & \xv{+4.5} & \xv{+3.0} & +5.6 & +1.2 & +2.5 & +4.5 & +2.5 & +2.3 \\
Charades-Ego {\scriptsize(ego, homes)} & +8.6 & +7.2 & +11.4 & \xv{+4.9} & \xv{+3.9} & +2.1 & +2.3 & +2.5 & +2.0 & +5.0 & +0.2 & +0.7 & +2.5 & 0.0 & +1.9 \\
\midrule\rowcolor{gray!18}\multicolumn{16}{l}{\textbf{Noisy data (in the wild, unscripted)}}\\
ActivityNet {\scriptsize(exo, YouTube)} & \xv{+10.8} & \xv{+7.6} & \xv{+8.9} & +2.2 & +1.1 & \xv{+3.7} & \xv{+3.8} & \xv{+3.3} & \xv{+2.2} & +4.7 & +0.2 & +2.1 & +2.5 & +0.4 & +2.8 \\
EgoLife {\scriptsize(ego, daily life)} & +8.1 & +8.1 & +10.9 & \xv{+7.8} & \xv{+3.6} & +1.8 & +2.4 & +3.9 & +3.1 & +3.7 & $-$0.5 & +0.9 & +3.0 & +0.8 & +1.9 \\
\bottomrule\end{tabular}\end{adjustbox}
\caption{\textbf{Robustness across views, protocols, data domains, and benchmarks.} Each source row trains a separate Qwen3.5-4B with unchanged TICK on clean or noisy unlabeled video. Left: zero-shot open-world recognition across source and target viewpoints (AND). Middle: ProbRes~\cite{probres} L1/L2 WUPS averaged over the three egocentric datasets, and TAG~\cite{dominguez2026tag} accuracy (EPIC top-1; EGTEA mean class). Right: temporal-task accuracy on TempCompass (TC)~\cite{liu2024tempcompass}, MVBench (MVB)~\cite{li2024mvbench}, TVBench (TVB)~\cite{cores2024lost}, and AoTBench (AoT)~\cite{xue2026seeing}. Frozen row: absolute scores; other rows: point gains. Shading marks cross-view transfer.}\label{tab:robust}\end{table*}

\subsection{Open-World Activity Recognition}
\label{sec:open_world_results}

Table~\ref{tab:main} evaluates zero-shot exocentric-to-egocentric open-world recognition, where models generate free-form action descriptions without candidate labels. Training only on unlabeled exocentric Charades video improves PEDANTS, NLI, UR9B, and AND for all five backbones across the three egocentric datasets. The gains hold across Qwen, GLM and MiMo, suggesting that the learning signal is not tied to one model family. Under the stricter agreement criterion (AND), gains range from 4.0 to 22.0 points across backbone--dataset pairs.

Gains in NLI and AND generally exceed those in WUPS, while official EPIC Verb@1, Noun@1, and Action@1 corroborate improved action--object recognition. WUPS improves in all but one setting: Qwen3.8-27B on EPIC decreases by 1.9 points despite gains in the other metrics. This disagreement suggests that lexical similarity may not fully capture improvements in free-form activity descriptions. After matching answer lengths, the advantage on length-sensitive PEDANTS largely disappears, while NLI, UR9B, AND and official EPIC action accuracy remain higher (Appendix~\ref{sec:s_len}).

TICK-trained Qwen3.5-4B exceeds frozen Qwen3.5-122B-A10B on PEDANTS, NLI, UR9B, and AND across all three datasets. It also exceeds Qwen3.5-35B-A3B on NLI, UR9B, and AND across all three.

\noindent\textbf{Transfer across viewpoints and data sources.}
Table~\ref{tab:robust} evaluates a separate Qwen3.5-4B trained on each of four unlabeled sources. AND improves in all 20 source--dataset combinations, covering the main exocentric-to-egocentric setting and the other three transfer directions. The unchanged recipe works with both clean and noisy video: ActivityNet and EgoLife improve the egocentric tests by 7.6 to 10.9 points, compared with 12.6 to 15.5 for clean, scripted Charades.

\subsection{Other Recognition Protocols and Temporal Tasks}
\label{sec:transfer_results}

\noindent\textbf{Generalization Across Openness Levels and Supplied Vocabularies.}
Although TICK learns unrestricted L3 recognition from unlabeled video, its gains extend to ProbRes L1 (compositional generalization) and L2 (domain-specific open-world recognition), as well as TAG, which supplies candidate activities. The Charades-trained Qwen3.5-4B improves official EPIC-KITCHENS action and noun accuracy by 7.9 and 10.0 points, respectively, and TAG accuracy on EPIC and EGTEA by 4.5 and 3.0 points. Under ProbRes L1 and L2, it improves all nine dataset--metric settings by 1.5 to 11.8 points. Models trained on the other clean and noisy sources also improve ProbRes and TAG (Table~\ref{tab:robust}). Full results are in Appendix~\ref{sec:s_probres}.

\noindent\textbf{Temporal understanding and general capabilities.}
Zero-shot transfer extends beyond activity recognition. Across the four training sources, 22 of 24 temporal evaluations improve, one is unchanged, and one decreases by 0.5 points. Gains cover state changes, motion direction and speed, and arrow of time, although none is explicitly optimized during training. For the Charades-trained model, MMBench, POPE, and MMLU change by at most 0.1 points, showing that these gains preserve the evaluated general visual and language capabilities (results in Appendix~\ref{sec:s_transfer}).

\begin{figure*}[t]\centering
\includegraphics[width=0.85\textwidth]{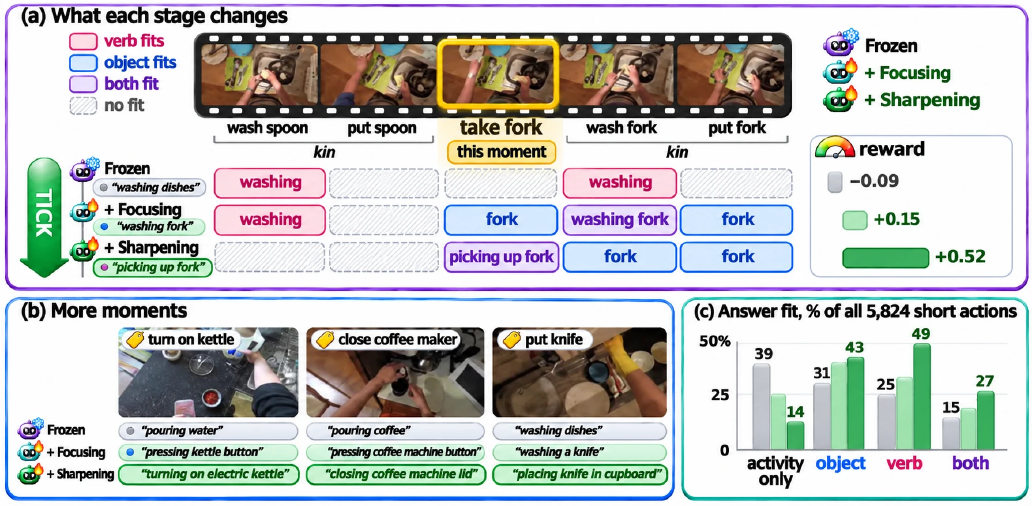}
\caption{\textbf{From broad activities to specific actions.} Qwen3.5-4B predictions after each TICK stage. (a,b) Selected examples; reward bars average approximately 400 clips per answer type, rather than the pictured clip. (c) Answer fit on 5,824 EPIC clips from verb classes with median duration $\leq$2 seconds. Verb and object totals include joint matches.}\label{fig:mech}\end{figure*}

\subsection{Ablation Studies}
\label{sec:ablations}
\begin{table}[tp]\centering\footnotesize
\begin{adjustbox}{max width=\linewidth}\begin{tabular}{lrrr}\toprule
Removed / replaced & PEDANTS & NLI & UR9B \\\midrule
Full method (absolute) & 64.4 & 49.7 & 59.0 \\
Stage 1 checkpoint (absolute) & 62.5 & 44.8 & 53.5 \\
\midrule\rowcolor{gray!18}\multicolumn{4}{l}{\textbf{Stage 1 (vs.\ Stage 1 checkpoint)}}\\
\quad w/o kin contrast (no $r_{\mathrm{gen}}$) & $-$10.8 & $-$11.2 & $-$7.7 \\
\midrule\rowcolor{gray!18}\multicolumn{4}{l}{\textbf{Stage 2 (vs.\ Ours)}}\\
\quad whole stage (Stage 1 alone) & $-$1.9 & $-$4.9 & $-$5.5 \\
\quad w/o kin contrast (raw P(yes), no $r_{\mathrm{ver}}$) & $-$30.7 & $-$34.0 & $-$25.2 \\
\midrule\rowcolor{gray!18}\multicolumn{4}{l}{\textbf{Stage order (vs.\ Ours)}}\\
\quad Stage 2 from base, no Stage 1 & $-$2.9 & $-$3.9 & $-$2.6 \\
\quad Stage 2 first, then Stage 1 & $-$3.3 & $-$2.4 & $-$2.3 \\
\midrule\rowcolor{gray!18}\multicolumn{4}{l}{\textbf{Charades labels, same videos (vs.\ Ours)}}\\
\quad SFT on labels & $-$33.6 & $-$37.6 & $-$30.4 \\
\quad RL with a label reward (answer matcher) & $-$20.8 & $-$27.2 & $-$18.5 \\
\bottomrule\end{tabular}\end{adjustbox}
\caption{Qwen3.5-4B ablations on evaluation subsets. Point changes from each named reference, averaged over three datasets.}\label{tab:abl}\end{table}

Table~\ref{tab:abl} examines temporal contrasts, training stages, and label supervision. Appendix~\ref{sec:s_controls} also examines stronger frozen-model prompts, form-only and random rewards, majority voting, and reliance on visual input.

\noindent\textbf{Importance of temporal contrast.}
Removing kin contrast from \textit{Focusing} reduces PEDANTS and NLI by 10.8 and 11.2 points, respectively. Replacing \textit{Sharpening}'s contrastive reward with raw $P(\mathrm{Yes})$ causes larger losses, suggesting that absolute plausibility alone provides insufficient supervision for moment-specific recognition.

\noindent\textbf{Complementarity of the learning stages.}
Removing \textit{Sharpening} reduces NLI by 4.9 points. Training \textit{Sharpening} directly from the pretrained model or reversing the stage order also underperforms the proposed sequence, although ordering has a smaller effect than temporal contrast.

Additional comparisons favor TICK's temporal-contrast reward over the tested EvoGround-style objective and its policy learning over inference-time reranking and reward-guided SFT (Appendix~\ref{sec:s_alt}).

\noindent\textbf{Unlabeled learning versus label supervision.}
Using the same Charades windows and training budget, SFT on activity labels falls below TICK by 33.6 PEDANTS, 37.6 NLI and 30.4 UR9B points. RL with a learned answer-matching reward also underperforms TICK and ends 9.0 PEDANTS points below the frozen model. A likely explanation is that Charades labels are too coarse to distinguish the specific actions within these short moments. These results support label-free temporal contrasts for learning moment-specific open-world recognition.

\noindent\textbf{Limitations.}
TICK focuses on recognizing activities within given temporal segments, leaving the joint discovery of event boundaries and open-ended activity hypotheses an open challenge. Its temporal contrasts rely on alternative moments from the same video, raising broader questions about learning from recurring activities, ambiguous interactions, and videos with limited temporal variation. Furthermore, evaluating unrestricted activity descriptions remains challenging, particularly in distinguishing linguistically equivalent expressions from subtle differences in action--object semantics and visual grounding.

\noindent\textbf{Qualitative Analysis.}
Figure~\ref{fig:mech} shows how \textit{Focusing} shifts broad activity descriptions toward relevant actions and objects, while \textit{Sharpening} resolves remaining ambiguities. For example, ``washing dishes'' becomes ``washing fork'' and then ``picking up fork.'' Across the 5,824-clip brief-action cohort defined in Fig.~\ref{fig:mech}, generic activity-only descriptions decrease from 39\% to 14\%, and correct verb--object matches increase from 15\% to 27\%. On all 9,668 EPIC clips, answers matching another annotated segment of the same video decrease from 26.6\% to 19.0\%, using the official verb and noun classes.

\section{Conclusion and Future Work}

We introduced TICK, which learns open-world activity recognition through temporal contrasts in unlabeled video, without external teachers or additional inference-time computation. Exocentric training enables zero-shot egocentric recognition across five backbones from three model families, with a 4B model outperforming frozen models up to 122B. The unchanged recipe extends to the other three transfer directions from clean and noisy sources. Gains extend to other recognition protocols and temporal-understanding tasks while preserving evaluated general capabilities.

\section*{LLM Usage Statement}
GPT-6 Astra and GPT-6.1 Sol were used to refine the writing for clarity and polishing. ImageGen was used to help edit figures, and Claude Opus 5.5 was used to help with code.

\bibliographystyle{ieeenat_fullname}
\bibliography{references}

@misc{probres,
  title = {{ProbRes: Probabilistic Jump Diffusion for Open-World Egocentric Activity Recognition}},
  author = {Kundu, Sanjoy and Vellamcheti, Shanmukha and Aakur, Sathyanarayanan N.},
  year = {2025},
  eprint = {2504.03948},
  archivePrefix = {arXiv},
  url = {https://arxiv.org/abs/2504.03948},
}

@misc{grpo,
  title = {{DeepSeekMath: Pushing the Limits of Mathematical Reasoning in Open Language Models}},
  author = {Shao, Zhihong and Wang, Peiyi and Zhu, Qihao and Xu, Runxin and Song, Junxiao and Bi, Xiao and Zhang, Haowei and Zhang, Mingchuan and Li, Y. K. and Wu, Y. and Guo, Daya},
  year = {2024},
  eprint = {2402.03300},
  archivePrefix = {arXiv},
  howpublished = {arXiv preprint},
  url = {https://arxiv.org/abs/2402.03300},
}

@misc{egoexo,
  title = {{Ego-Exo: Transferring Visual Representations from Third-person to First-person Videos}},
  author = {Li, Yanghao and Nagarajan, Tushar and Xiong, Bo and Grauman, Kristen},
  year = {2021},
  eprint = {2104.07905},
  archivePrefix = {arXiv},
  howpublished = {arXiv preprint},
  url = {https://arxiv.org/abs/2104.07905},
}

@misc{embed,
  title = {{Unlocking Exocentric Video-Language Data for Egocentric Video Representation Learning}},
  author = {Dou, Zi-Yi and Yang, Xitong and Nagarajan, Tushar and Wang, Huiyu and Huang, Jing and Peng, Nanyun and Kitani, Kris and Chu, Fu-Jen},
  year = {2024},
  eprint = {2408.03567},
  archivePrefix = {arXiv},
  url = {https://arxiv.org/abs/2408.03567},
}

@inproceedings{guo2024uncertainty,
  title={Uncertainty-aware action decoupling transformer for action anticipation},
  author={Guo, Hongji and Agarwal, Nakul and Lo, Shao-Yuan and Lee, Kwonjoon and Ji, Qiang},
  booktitle={2024 IEEE/CVF Conference on Computer Vision and Pattern Recognition (CVPR)},
  pages={18644--18654},
  year={2024},
  organization={IEEE}
}

@inproceedings{wang2023pdpp,
  title={Pdpp: Projected diffusion for procedure planning in instructional videos},
  author={Wang, Hanlin and Wu, Yilu and Guo, Sheng and Wang, Limin},
  booktitle={Proceedings of the IEEE/CVF Conference on Computer Vision and Pattern Recognition},
  pages={14836--14845},
  year={2023}
}

@article{wang2021actionclip,
  title={Actionclip: A new paradigm for video action recognition},
  author={Wang, Mengmeng and Xing, Jiazheng and Liu, Yong},
  journal={arXiv preprint arXiv:2109.08472},
  year={2021}
}

@inproceedings{sigurdsson2016hollywood,
  title={Hollywood in Homes: Crowdsourcing Data Collection for Activity Understanding},
  author={Sigurdsson, Gunnar A. and Varol, G{"u}l and Wang, Xiaolong and Farhadi, Ali and Laptev, Ivan and Gupta, Abhinav},
  booktitle={European Conference on Computer Vision (ECCV)},
  year={2016}
}

@misc{qwen35models2026,
  author={{Qwen Team}},
  title={{Qwen3.5} Model Family},
  year={2026},
  howpublished={\url{https://huggingface.co/Qwen/Qwen3.5-4B}},
  note={Official model cards for the 4B, 9B, 35B-A3B, and 122B-A10B checkpoints}
}

@misc{qwen38models2026,
  author={{Qwen Team}},
  title={{Qwen3.8-27B} Model Card},
  year={2026},
  howpublished={\url{https://huggingface.co/Qwen/Qwen3.8-27B}}
}

@inproceedings{ni2022expanding,
  title={Expanding Language-Image Pretrained Models for General Video Recognition},
  author={Ni, Bolin and Peng, Houwen and Chen, Minghao and Zhang, Songyang and Meng, Gaofeng and Fu, Jianlong and Xiang, Shiming and Ling, Haibin},
  booktitle={European Conference on Computer Vision (ECCV)},
  year={2022}
}

@article{dominguez2026tag,
  title={From Frames to Temporal Graphs: In-Context Egocentric Action Recognition with Vision-Language Models},
  author={Dominguez-Dager, Bessie and Gomez-Donoso, Francisco and Cazorla, Miguel and Pollefeys, Marc and Barath, Daniel and Bauer, Zuria},
  journal={arXiv preprint arXiv:2606.15417},
  year={2026}
}

@inproceedings{li2023pope,
  title={Evaluating Object Hallucination in Large Vision-Language Models},
  author={Li, Yifan and Du, Yifan and Zhou, Kun and Wang, Jinpeng and Zhao, Wayne Xin and Wen, Ji-Rong},
  booktitle={Proceedings of the 2023 Conference on Empirical Methods in Natural Language Processing},
  year={2023},
  url={https://aclanthology.org/2023.emnlp-main.20/}
}

@inproceedings{hendrycks2021mmlu,
  title={Measuring Massive Multitask Language Understanding},
  author={Hendrycks, Dan and Burns, Collin and Basart, Steven and Zou, Andy and Mazeika, Mantas and Song, Dawn and Steinhardt, Jacob},
  booktitle={International Conference on Learning Representations},
  year={2021}
}

@article{bai2025qwen3,
  title={Qwen3-vl technical report},
  author={Bai, Shuai and Cai, Yuxuan and Chen, Ruizhe and Chen, Keqin and Chen, Xionghui and Cheng, Zesen and Deng, Lianghao and Ding, Wei and Gao, Chang and Ge, Chunjiang and others},
  journal={arXiv preprint arXiv:2511.21631},
  year={2025}
}

@techreport{gemini3pro2026,
  author      = {{Google DeepMind}},
  title       = {Gemini 3 Pro Model Card},
  institution = {Google DeepMind},
  year        = {2026},
  url         = {https://storage.googleapis.com/deepmind-media/Model-Cards/Gemini-3-Pro-Model-Card.pdf}
}

@techreport{openai2026gpt6,
  author      = {{OpenAI}},
  title       = {GPT-6 Astra System Card},
  institution = {OpenAI},
  year        = {2026},
  url         = {https://deploymentsafety.openai.com/gpt-6-astra}
}

@article{chen2025craft,
  title={CRAFT-E: A Neuro-Symbolic Framework for Embodied Affordance Grounding},
  author={Chen, Zhou and Lin, Joe and Bulgin, Carson and Aakur, Sathyanarayanan N},
  journal={arXiv preprint arXiv:2512.04231},
  year={2025}
}

@inproceedings{kundu2024discovering,
  title={Discovering novel actions from open world egocentric videos with object-grounded visual commonsense reasoning},
  author={Kundu, Sanjoy and Trehan, Shubham and Aakur, Sathyanarayanan N},
  booktitle={European Conference on Computer Vision},
  pages={39--56},
  year={2024},
  organization={Springer}
}

@article{aakur2019generating,
  title={Generating open world descriptions of video using common sense knowledge in a pattern theory framework},
  author={Aakur, Sathyanarayanan and de Souza, Fillipe and Sarkar, Sudeep},
  journal={Quarterly of Applied Mathematics},
  volume={77},
  number={2},
  pages={323--356},
  year={2019}
}

@article{aakur2022knowledge,
  title={Knowledge guided learning: Open world egocentric action recognition with zero supervision},
  author={Aakur, Sathyanarayanan N and Kundu, Sanjoy and Gunti, Nikhil},
  journal={Pattern recognition letters},
  volume={156},
  pages={38--45},
  year={2022},
  publisher={Elsevier}
}

@article{dai2024gpt4ego,
  title={GPT4Ego: unleashing the potential of pre-trained models for zero-shot egocentric action recognition},
  author={Dai, Guangzhao and Shu, Xiangbo and Wu, Wenhao and Yan, Rui and Zhang, Jiachao},
  journal={IEEE Transactions on Multimedia},
  volume={27},
  pages={401--413},
  year={2024},
  publisher={IEEE}
}

@inproceedings{gesualdi2026egoafford,
  title={EgoAfford: Affordance-Aware Zero-Shot Open-Vocabulary Egocentric Action Recognition},
  author={Gesualdi, Davide and Santambrogio, Riccardo and Palermo, Francesca and Plizzari, Chiara and Mentasti, Simone and Matteucci, Matteo},
  booktitle={International Conference on Pattern Recognition},
  pages={92--107},
  year={2026},
  organization={Springer}
}

@misc{jung2026evogroundselfevolvingvideoagents,
      title={EvoGround: Self-Evolving Video Agents for Video Temporal Grounding}, 
      author={Minjoon Jung and Byoung-Tak Zhang and Lorenzo Torresani},
      year={2026},
      eprint={2605.13803},
      archivePrefix={arXiv},
      primaryClass={cs.CV},
      url={https://arxiv.org/abs/2605.13803}, 
}

@article{liu2026moment,
  title={Moment-Video: Diagnosing Temporal Fidelity of Video MLLMs on Momentary Visual Events},
  author={Liu, Xiaolin and Zhu, Yilun and Zhao, Xiangyu and Wang, Xuehui and Li, Yan and Li, Xin and Cao, Haoyu and Sun, Xing and Zhang, Shaofeng and Yang, Xu and others},
  journal={arXiv preprint arXiv:2606.02522},
  year={2026}
}

@article{chakraborty2026not,
  title={Not Another Text Benchmark: Putting the" Visual" Back in Visual Question Answering for Large Video Models},
  author={Chakraborty, Rwiddhi and Wang, Yinong Oliver and Zhang, Cheng and Bai, Fan and Yu, Zhuoran and Kampffmeyer, Michael and Lee, Yong Jae and De la Torre, Fernando and Jenssen, Robert},
  journal={arXiv preprint arXiv:2609.17112},
  year={2026}
}

@article{wang2022self,
  title={Self-consistency improves chain of thought reasoning in language models},
  author={Wang, Xuezhi and Wei, Jason and Schuurmans, Dale and Le, Quoc and Chi, Ed and Narang, Sharan and Chowdhery, Aakanksha and Zhou, Denny},
  journal={arXiv preprint arXiv:2203.11171},
  year={2022}
}

@inproceedings{chou2026test,
  title={Test-Time Consistency in Vision Language Models},
  author={Chou, Shih-Han and Chandhok, Shivam and Little, James J and Sigal, Leonid},
  booktitle={2026 IEEE/CVF Winter Conference on Applications of Computer Vision (WACV)},
  pages={7789--7798},
  year={2026},
  organization={IEEE}
}

@article{han2025self,
  title={Self-Consistency as a Free Lunch: Reducing Hallucinations in Vision-Language Models via Self-Reflection},
  author={Han, Mingfei and Hao, Haihong and Zhou, Jinxing and Li, Zhihui and Zheng, Yuhui and Deng, Xueqing and Yang, Linjie and Chang, Xiaojun},
  journal={arXiv preprint arXiv:2509.23236},
  year={2025}
}

@article{damen2020epic,
  title={The epic-kitchens dataset: Collection, challenges and baselines},
  author={Damen, Dima and Doughty, Hazel and Farinella, Giovanni Maria and Fidler, Sanja and Furnari, Antonino and Kazakos, Evangelos and Moltisanti, Davide and Munro, Jonathan and Perrett, Toby and Price, Will and others},
  journal={IEEE Transactions on Pattern Analysis and Machine Intelligence},
  volume={43},
  number={11},
  pages={4125--4141},
  year={2020},
  publisher={IEEE}
}

@article{damen2022rescaling,
  title={Rescaling egocentric vision: Collection, pipeline and challenges for epic-kitchens-100},
  author={Damen, Dima and Doughty, Hazel and Farinella, Giovanni Maria and Furnari, Antonino and Kazakos, Evangelos and Ma, Jian and Moltisanti, Davide and Munro, Jonathan and Perrett, Toby and Price, Will and others},
  journal={International Journal of Computer Vision},
  volume={130},
  number={1},
  pages={33--55},
  year={2022},
  publisher={Springer}
}

@article{sigurdsson2018charades,
  title={Charades-ego: A large-scale dataset of paired third and first person videos},
  author={Sigurdsson, Gunnar A and Gupta, Abhinav and Schmid, Cordelia and Farhadi, Ali and Alahari, Karteek},
  journal={arXiv preprint arXiv:1804.09626},
  year={2018}
}

@article{hu2021lora,
  title={Lora: Low-rank adaptation of large language models},
  author={Hu, Edward J and Shen, Yelong and Wallis, Phillip and Allen-Zhu, Zeyuan and Li, Yuanzhi and Wang, Shean and Wang, Lu and Chen, Weizhu},
  journal={arXiv preprint arXiv:2106.09685},
  year={2021}
}

@inproceedings{li2013learning,
  title={Learning to predict gaze in egocentric video},
  author={Li, Yin and Fathi, Alireza and Rehg, James M},
  booktitle={Proceedings of the IEEE international conference on computer vision},
  pages={3216--3223},
  year={2013}
}

@inproceedings{fathi2012learning,
  title={Learning to recognize daily actions using gaze},
  author={Fathi, Alireza and Li, Yin and Rehg, James M},
  booktitle={European Conference on Computer Vision},
  pages={314--327},
  year={2012},
  organization={Springer}
}

@inproceedings{li2024pedants,
  title={PEDANTS: Cheap but effective and interpretable answer equivalence},
  author={Li, Zongxia and Mondal, Ishani and Nghiem, Huy and Liang, Yijun and Boyd-Graber, Jordan Lee},
  booktitle={Findings of the Association for Computational Linguistics: EMNLP 2024},
  pages={9373--9398},
  year={2024}
}

@article{wang2025unified,
  title={Unified reward model for multimodal understanding and generation},
  author={Wang, Yibin and Zang, Yuhang and Li, Hao and Jin, Cheng and Wang, Jiaqi},
  journal={arXiv preprint arXiv:2503.05236},
  year={2025}
}

@article{he2020deberta,
  title={Deberta: Decoding-enhanced bert with disentangled attention},
  author={He, Pengcheng and Liu, Xiaodong and Gao, Jianfeng and Chen, Weizhu},
  journal={arXiv preprint arXiv:2006.03654},
  year={2020}
}

@article{he2021debertav3,
  title={Debertav3: Improving deberta using electra-style pre-training with gradient-disentangled embedding sharing},
  author={He, Pengcheng and Gao, Jianfeng and Chen, Weizhu},
  journal={arXiv preprint arXiv:2111.09543},
  year={2021}
}

@inproceedings{wu1994verb,
  title={Verb semantics and lexical selection},
  author={Wu, Zhibiao and Palmer, Martha},
  booktitle={32nd Annual Meeting of the Association for Computational Linguistics},
  pages={133--138},
  year={1994}
}

@article{miller1995wordnet,
  title={WordNet: a lexical database for English},
  author={Miller, George A},
  journal={Communications of the ACM},
  volume={38},
  number={11},
  pages={39--41},
  year={1995},
  publisher={ACM, New York, NY, USA}
}

@inproceedings{liu2024tempcompass,
  title={Tempcompass: Do video llms really understand videos?},
  author={Liu, Yuanxin and Li, Shicheng and Liu, Yi and Wang, Yuxiang and Ren, Shuhuai and Li, Lei and Chen, Sishuo and Sun, Xu and Hou, Lu},
  booktitle={Findings of the Association for Computational Linguistics: ACL 2024},
  pages={8731--8772},
  year={2024}
}

@inproceedings{li2024mvbench,
  title={Mvbench: A comprehensive multi-modal video understanding benchmark},
  author={Li, Kunchang and Wang, Yali and He, Yinan and Li, Yizhuo and Wang, Yi and Liu, Yi and Wang, Zun and Xu, Jilan and Chen, Guo and Luo, Ping and others},
  booktitle={Proceedings of the IEEE/CVF conference on computer vision and pattern recognition},
  pages={22195--22206},
  year={2024}
}

@article{cores2024lost,
  title={Lost in time: A new temporal benchmark for videollms},
  author={Cores, Daniel and Dorkenwald, Michael and Mucientes, Manuel and Snoek, Cees GM and Asano, Yuki M},
  journal={arXiv preprint arXiv:2410.07752},
  year={2024}
}

@article{xue2026seeing,
  title={Seeing the arrow of time in large multimodal models},
  author={Xue, Zihui Sherry and Luo, Romy and Grauman, Kristen},
  journal={Advances in Neural Information Processing Systems},
  volume={38},
  pages={90925--90955},
  year={2026}
}

@inproceedings{liu2024mmbench,
  title={Mmbench: Is your multi-modal model an all-around player?},
  author={Liu, Yuan and Duan, Haodong and Zhang, Yuanhan and Li, Bo and Zhang, Songyang and Zhao, Wangbo and Yuan, Yike and Wang, Jiaqi and He, Conghui and Liu, Ziwei and others},
  booktitle={European conference on computer vision},
  pages={216--233},
  year={2024},
  organization={Springer}
}

@article{yue2025mimo,
  title={Mimo-vl technical report},
  author={Yue, Zihao and Lin, Zhenru and Song, Yifan and Wang, Weikun and Ren, Shuhuai and Gu, Shuhao and Li, Shicheng and Li, Peidian and Zhao, Liang and Li, Lei and others},
  journal={arXiv preprint arXiv:2506.03569},
  year={2025}
}

@misc{zai2025glm46vflash,
  author       = {{Z.ai}},
  title        = {{GLM-4.6V-Flash}},
  year         = {2025},
  howpublished = {\url{https://huggingface.co/zai-org/GLM-4.6V-Flash}},
  note         = {Accessed: 2026-11-11}
}

@inproceedings{pramanick2023egovlpv2,
  title={Egovlpv2: Egocentric video-language pre-training with fusion in the backbone},
  author={Pramanick, Shraman and Song, Yale and Nag, Sayan and Lin, Kevin Qinghong and Shah, Hardik and Shou, Mike Zheng and Chellappa, Rama and Zhang, Pengchuan},
  booktitle={2023 IEEE/CVF International Conference on Computer Vision (ICCV)},
  pages={5262--5274},
  year={2023},
  organization={IEEE}
}

@inproceedings{lai2024lego,
  title={Lego: Learning egocentric action frame generation via visual instruction tuning},
  author={Lai, Bolin and Dai, Xiaoliang and Chen, Lawrence and Pang, Guan and Rehg, James M and Liu, Miao},
  booktitle={European Conference on Computer Vision},
  pages={135--155},
  year={2024},
  organization={Springer}
}

@inproceedings{lin2022egocentric,
  title={Egocentric video-language pretraining},
  author={Lin, Kevin Qinghong and Wang, Jinpeng and Soldan, Mattia and Wray, Michael and Yan, Rui and Xu, Eric Z and Gao, Difei and Tu, Rong-Cheng and Zhao, Wenzhe and Kong, Weijie and Cai, Cheng and others},
  booktitle={Advances in Neural Information Processing Systems},
  volume={35},
  pages={7575--7586},
  year={2022}
}

@inproceedings{zhao2023learning,
  title={Learning video representations from large language models},
  author={Zhao, Yue and Misra, Ishan and Kr{\"a}henb{\"u}hl, Philipp and Girdhar, Rohit},
  booktitle={Proceedings of the IEEE/CVF Conference on Computer Vision and Pattern Recognition},
  pages={6586--6597},
  year={2023}
}

@inproceedings{ashutosh2023hiervl,
  title={HierVL: Learning hierarchical video-language embeddings},
  author={Ashutosh, Kumar and Girdhar, Rohit and Torresani, Lorenzo and Grauman, Kristen},
  booktitle={Proceedings of the IEEE/CVF Conference on Computer Vision and Pattern Recognition},
  pages={23066--23078},
  year={2023}
}

@inproceedings{chatterjee2023opening,
  title     = {Opening the Vocabulary of Egocentric Actions},
  author    = {Chatterjee, Dibyadip and Sener, Fadime and Ma, Shugao and Yao, Angela},
  booktitle = {Advances in Neural Information Processing Systems},
  volume    = {36},
  pages     = {33174--33187},
  year      = {2023},
  doi       = {10.52202/075280-1440},
  url       = {https://proceedings.neurips.cc/paper_files/paper/2023/hash/690e82a09bcb3f101831962bf3cb54ec-Abstract-Conference.html}
}

@article{li2026videoopd,
  title   = {Video-OPD: Efficient Post-Training of Multimodal Large Language Models for Temporal Video Grounding via On-Policy Distillation},
  author  = {Li, Jiaze and Yin, Hao and Xu, Haoran and Xu, Boshen and Tan, Wenhui and He, Zewen and Ju, Jianzhong and Luo, Zhenbo and Luan, Jian},
  journal = {arXiv preprint arXiv:2602.02994},
  year    = {2026},
  eprint  = {2602.02994},
  archivePrefix = {arXiv},
  url     = {https://arxiv.org/abs/2602.02994}
}

@inproceedings{lin2023univtg,
  title     = {UniVTG: Towards Unified Video-Language Temporal Grounding},
  author    = {Lin, Kevin Qinghong and Zhang, Pengchuan and Chen, Joya and Pramanick, Shraman and Gao, Difei and Wang, Alex Jinpeng and Yan, Rui and Shou, Mike Zheng},
  booktitle = {Proceedings of the IEEE/CVF International Conference on Computer Vision (ICCV)},
  pages     = {2794--2804},
  year      = {2023},
  url       = {https://openaccess.thecvf.com/content/ICCV2023/html/Lin_UniVTG_Towards_Unified_Video-Language_Temporal_Grounding_ICCV_2023_paper.html}
}

@inproceedings{zhang2026timelens,
  title     = {TimeLens: Rethinking Video Temporal Grounding with Multimodal LLMs},
  author    = {Zhang, Jun and Wang, Teng and Ge, Yuying and Ge, Yixiao and Li, Xinhao and Wang, Limin},
  booktitle = {Proceedings of the IEEE/CVF Conference on Computer Vision and Pattern Recognition (CVPR)},
  pages     = {10419--10429},
  year      = {2026},
  month     = {June},
  url       = {https://openaccess.thecvf.com/content/CVPR2026/html/Zhang_TimeLens_Rethinking_Video_Temporal_Grounding_with_Multimodal_LLMs_CVPR_2026_paper.html}
}

@INPROCEEDINGS{9157165,
  author={Mun, Jonghwan and Cho, Minsu and Han, Bohyung},
  booktitle={2020 IEEE/CVF Conference on Computer Vision and Pattern Recognition (CVPR)}, 
  title={Local-Global Video-Text Interactions for Temporal Grounding}, 
  year={2020},
  volume={},
  number={},
  pages={10807-10816},
  doi={10.1109/CVPR42600.2020.01082}}

@inproceedings{wang2023scott,
  title     = {{SCOTT}: Self-Consistent Chain-of-Thought Distillation},
  author    = {Wang, Peifeng and Wang, Zhengyang and Li, Zheng and Gao, Yifan and Yin, Bing and Ren, Xiang},
  booktitle = {Proceedings of the 61st Annual Meeting of the Association for Computational Linguistics (Volume 1: Long Papers)},
  pages     = {5546--5558},
  year      = {2023},
  month     = {July},
  address   = {Toronto, Canada},
  publisher = {Association for Computational Linguistics},
  doi       = {10.18653/v1/2023.acl-long.304},
  url       = {https://aclanthology.org/2023.acl-long.304/}
}

@inproceedings{liang_2026_consistrm,
    title = "{C}onsist{RM}: Improving Generative Reward Models via Consistency-Aware Self-Training",
    author = "Liang, Yu  and
      Liu, Liangxin  and
      Wang, Longzheng  and
      Wangyan  and
      Yueyang, Zhang  and
      Xia, Long  and
      Sun, Zhiyuan  and
      Shi, Daiting",
    editor = "Liakata, Maria  and
      Moreira, Viviane P.  and
      Zhang, Jiajun  and
      Jurgens, David",
    booktitle = "Proceedings of the 64th Annual Meeting of the {A}ssociation for {C}omputational {L}inguistics (Volume 1: Long Papers)",
    month = jul,
    year = "2026",
    address = "San Diego, California, United States",
    publisher = "Association for Computational Linguistics",
    url = "https://aclanthology.org/2026.acl-long.1830/",
    doi = "10.18653/v1/2026.acl-long.1830",
    pages = "39449--39466",
    ISBN = "979-8-89176-390-6",
}

@inproceedings{feng2025videor1,
  title     = {{Video-R1}: Reinforcing Video Reasoning in {MLLMs}},
  author    = {Feng, Kaituo and Gong, Kaixiong and Li, Bohao and Guo, Zonghao and Wang, Yibing and Peng, Tianshuo and Wu, Junfei and Zhang, Xiaoying and Wang, Benyou and Yue, Xiangyu},
  booktitle = {Advances in Neural Information Processing Systems},
  volume    = {38},
  pages     = {109844--109867},
  year      = {2025},
  doi       = {10.52202/085713-3310},
  url       = {https://proceedings.neurips.cc/paper_files/paper/2025/hash/8eb3976840e08b80dda9667562574246-Abstract-Conference.html}
}

@misc{xu2026incentivizing,
      title={Incentivizing Temporal-Awareness in Egocentric Video Understanding Models}, 
      author={Zhiyang Xu and Tian Qin and Bowen Jin and Zhengfeng Lai and Meng Cao and Lifu Huang and Peng Zhang},
      year={2026},
      eprint={2603.27184},
      archivePrefix={arXiv},
      primaryClass={cs.CV},
      url={https://arxiv.org/abs/2603.27184}, 
}

@inproceedings{fang2026vissr1,
  title     = {{ViSS-R1}: Self-Supervised Reinforcement Video Reasoning},
  author    = {Fang, Bo and Song, YuXin and Sun, Haoyuan and Zhang, Xinyao and Wu, Qiangqiang and Wu, Wenhao and Chan, Antoni B.},
  booktitle = {Proceedings of the IEEE/CVF Conference on Computer Vision and Pattern Recognition (CVPR) Workshops},
  pages     = {11190--11200},
  year      = {2026},
  month     = {June},
  url       = {https://openaccess.thecvf.com/content/CVPR2026W/GRAIL-V/html/Fang_ViSS-R1_Self-Supervised_Reinforcement_Video_Reasoning_CVPRW_2026_paper.html}
}

@inproceedings{caba2015activitynet,
  title={ActivityNet: A large-scale video benchmark for human activity understanding},
  author={Caba Heilbron, Fabian and Escorcia, Victor and Ghanem, Bernard and Niebles, Juan Carlos},
  booktitle={CVPR},
  year={2015}
}

@inproceedings{yang2025egolife,
  title={EgoLife: Towards egocentric life assistant},
  author={Yang, Jingkang and others},
  booktitle={CVPR},
  year={2025}
}

@inproceedings{kuehne2014language,
  title={The language of actions: Recovering the syntax and semantics of goal-directed human activities},
  author={Kuehne, Hilde and Arslan, Ali and Serre, Thomas},
  booktitle={CVPR},
  year={2014}
}

@misc{hgr,
  title={Hallucinate, Ground, Repeat: A Framework for Generalized Visual Relationship Detection},
  author={Vellamcheti, Shanmukha and Kundu, Sanjoy and Aakur, Sathyanarayanan N.},
  year={2025}, eprint={2506.05651}, archivePrefix={arXiv},
  url={https://arxiv.org/abs/2506.05651}
}

@misc{cvtbench,
  title={{CVT-Bench}: Probing Spatial-State Integrity through Counterfactual Viewpoint Transformations},
  author={Vellamcheti, Shanmukha and Kothapalli, Uday Kiran and Bhowmick, Disharee and Aakur, Sathyanarayanan N.},
  year={2026}, eprint={2603.21114}, archivePrefix={arXiv},
  url={https://arxiv.org/abs/2603.21114}
}

@article{rohrbach2016recognizing,
  title={Recognizing fine-grained and composite activities using hand-centric features and script data},
  author={Rohrbach, Marcus and Rohrbach, Anna and Regneri, Michaela and Amin, Sikandar and Andriluka, Mykhaylo and Pinkal, Manfred and Schiele, Bernt},
  journal={IJCV},
  year={2016}
}

\clearpage
\twocolumn[{\centering{\LARGE\bfseries Appendix\par}\vspace{1.5em}}]
\appendix
\setcounter{table}{0}\setcounter{figure}{0}
\renewcommand{\thetable}{S\arabic{table}}\renewcommand{\thefigure}{S\arabic{figure}}
\renewcommand{\theHtable}{S\arabic{table}}\renewcommand{\theHfigure}{S\arabic{figure}}
\renewcommand{\dblfloatpagefraction}{0.9}\renewcommand{\floatpagefraction}{0.9}\renewcommand{\topfraction}{0.95}\renewcommand{\dbltopfraction}{0.95}\renewcommand{\bottomfraction}{0.8}\renewcommand{\textfraction}{0.05}\setcounter{topnumber}{4}\setcounter{dbltopnumber}{3}\setcounter{bottomnumber}{3}\setcounter{totalnumber}{8}

\noindent This appendix gives the training and evaluation details, full results, controls and alternatives, and additional analyses and examples. Unless stated otherwise, results are for Qwen3.5-4B trained on unlabeled Charades video, the main setting of the paper. Controls and ablations use the evaluation subsets defined in Sec.~\ref{sec:s_eval}.

\noindent\textbf{Contents.}
{\raggedright\begin{itemize}\setlength{\itemsep}{1pt}\setlength{\parskip}{0pt}\setlength{\topsep}{2pt}
\item[--] \textbf{Setup:} training settings and selected checkpoints (Sec.~\ref{sec:s_train}, Tables~\ref{tab:s_hparams}--\ref{tab:s_steps}); evaluation protocol and subsets (Sec.~\ref{sec:s_eval}); checkpoint selection (Sec.~\ref{sec:s_select}, Table~\ref{tab:s_heldout}).
\item[--] \textbf{Full results:} per-dataset results with intervals (Sec.~\ref{sec:s_ci}, Table~\ref{tab:s_ci}); answer-length matching (Sec.~\ref{sec:s_len}, Table~\ref{tab:s_len}); other recognition protocols (Sec.~\ref{sec:s_probres}, Table~\ref{tab:s_probres}); temporal tasks and general capabilities (Sec.~\ref{sec:s_transfer}, Tables~\ref{tab:s_temporal}--\ref{tab:s_whole}).
\item[--] \textbf{Controls and alternatives:} prompting, reward controls and use of the frames (Sec.~\ref{sec:s_controls}, Tables~\ref{tab:s_prompt}--\ref{tab:s_rel}); alternative rewards and policy learning (Sec.~\ref{sec:s_alt}, Table~\ref{tab:s_alt}); label supervision (Sec.~\ref{sec:s_label}, Table~\ref{tab:s_label}); run-to-run variation (Sec.~\ref{sec:s_seed}, Table~\ref{tab:s_seed}).
\item[--] \textbf{Analysis and examples:} answer fit and wrong-moment analysis (Sec.~\ref{sec:s_mech}, Table~\ref{tab:s_mech}); answer flips and qualitative examples (Sec.~\ref{sec:s_qual}, Table~\ref{tab:s_flips}, Figs.~\ref{fig:s_qual_ego}--\ref{fig:s_qual_exo}).
\end{itemize}\par}

\section{Training and optimization details}
\label{sec:s_train}
\textbf{Models and adapters.} Both stages train LoRA adapters (rank 16, alpha 32) on the policy model. The critic in both stages is the frozen base model with the adapter switched off, so no external model or teacher enters training. Table~\ref{tab:s_hparams} lists all settings for Qwen3.5-4B.

\textbf{Training data.} Training uses unlabeled Charades training videos. Each video is split into four equal parts with one 4-s window drawn from each; no label, caption or boundary is read. For Qwen3.5-4B, Focusing (Stage~1) trains on 400 moments from 100 videos and Sharpening (Stage~2) on 1,120 moments from 478 other videos. Sharpening starts from the Focusing checkpoint. The models trained on Charades-Ego, ActivityNet and EgoLife (Table~\ref{tab:robust}) use the same recipe, update counts and moment budget as the Charades-trained Qwen3.5-4B.

\textbf{Focusing reward.} For an answer $y$ to window $w$, the frozen model scores $\log p(y \mid w)$, summed over the sampled tokens. The negatives are the three other windows of the same video and $w$ played in reverse. The highest-scoring negative is dropped, and the reward is $\log p(y\mid w)$ minus the log-mean-exp of the remaining three, clipped to $[-2, 4]$. An answer must have 2 to 5 words and start with a word that has a WordNet verb sense; otherwise it receives $-3$. When the current policy gives $y$ no higher likelihood with the real frames than with 12 mid-gray frames, 2 is subtracted. Advantages are normalized within the 16 answers of a window and multiplied by a verb-agreement weight $\min(1, \max(0.25, 2s))$, where $s$ is the share of the 16 answers whose first verb equals the most common one.

\textbf{Sharpening reward.} The frozen critic answers ``Does the DURING segment show the person \textit{answer}? Answer Yes or No.'' with 6 frames before, 12 during and 6 after the moment. The verification score is $\sigma(\ell_{\text{Yes}} - \ell_{\text{No}})$ of its next token, and the reward is the score on the target moment minus the mean score on the three other windows of the same video. The policy itself sees only the 12 frames of the moment. The KL reference starts at the Focusing checkpoint and moves to the current checkpoint every 30 updates.

\begin{table}[!tb]\centering\footnotesize
\begin{adjustbox}{max width=\linewidth}\begin{tabular}{lll}\toprule
Setting & Focusing (Stage 1) & Sharpening (Stage 2) \\\midrule
Updates (4B) & 50 & 70 \\
Windows per update & 8 (2 videos $\times$ 4) & 16 \\
Answers per window & 16 & 10 \\
Temperature / max tokens & 1.0 / 24 & 1.0 / 24 \\
Reward & likelihood contrast & verification contrast \\
Reward range & clipped to $[-2, 4]$ & $[-1, 1]$ \\
Answer-form failure & $-3$ & $-3$ \\
Gray-frame penalty & $-2$ & none \\
Advantage weight & verb agreement, $[0.25, 1]$ & 1 \\
Critic frames & 12 & 6 before, 12 during, 6 after \\
KL coefficient & 0.1 & 0.1 \\
KL reference & frozen base & Stage 1, moved every 30 updates \\
Optimizer & AdamW, constant 2e-5 & AdamW, constant 2e-5 \\
LoRA rank / alpha & 16 / 32 & 16 / 32 \\
Gradient clip & 1.0 & 1.0 \\
\midrule
Inference & \multicolumn{2}{l}{12 frames, greedy, 24 tokens, one call per clip} \\
\bottomrule\end{tabular}\end{adjustbox}
\caption{Training settings for Qwen3.5-4B. The critic in both stages is the frozen base model.}\label{tab:s_hparams}\end{table}

\begin{table}[!tb]\centering\footnotesize
\begin{adjustbox}{max width=\linewidth}\begin{tabular}{lrrrr}\toprule
 & \multicolumn{2}{c}{Focusing} & \multicolumn{2}{c}{Sharpening} \\
Backbone & Updates & Videos / moments & Updates & Videos / moments \\\midrule
Qwen3.5-4B & 50 & 100 / 400 & 70 & 478 / 1,120 \\
Qwen3.5-9B & 40 & 80 / 320 & 50 & 430 / 800 \\
Qwen3.8-27B & 70 & 140 / 560 & 100 & 500 / 1,600 \\
MiMo-VL-7B-RL & 40 & 80 / 320 & 80 & 493 / 1,280 \\
GLM-4.6V-Flash & 40 & 80 / 320 & 40 & 393 / 640 \\
\bottomrule\end{tabular}\end{adjustbox}
\caption{Selected checkpoint of each backbone and the unlabeled Charades data it saw up to that update.}\label{tab:s_steps}\end{table}

\section{Evaluation protocol}
\label{sec:s_eval}
\textbf{Answers and metrics.} Every model receives 12 uniformly sampled frames of the annotated segment and generates one free-form verb--object description, without candidate labels. Predictions and references of every system are normalized in the same way: punctuation, leading subjects, articles and aspect wrappers are removed, and case and verb and noun forms are standardized. PEDANTS and UR9B accept an answer at a score of at least 0.5, NLI accepts it when the answer entails the reference, and AND requires all three to accept. WUPS is scaled by 100. On EPIC-KITCHENS-100, answers are also mapped to the official verb and noun classes, which gives the judge-free Verb@1, Noun@1 and Action@1 (verb and noun both correct).

\textbf{Cohorts.} The evaluated test cohorts are EPIC-KITCHENS-100 (9,668 segments), GTEA Gaze (113 windows), GTEA Gaze+ (3,288 windows), Breakfast (8,449 segments from 503 recordings across its four splits) and the official MPII Cooking 2 test split (2,081 segments from 42 sequences). A GTEA window can overlap several annotated actions; each window--reference pair is one scoring unit.

\textbf{Evaluation subsets.} Ablations and controls (Table~\ref{tab:abl} and Secs.~\ref{sec:s_len}--\ref{sec:s_seed}) use the EPIC, GTEA Gaze+ and GTEA Gaze cohorts without the 1,931 checkpoint-selection clips (Sec.~\ref{sec:s_select}): EPIC 8,592 clips, GTEA Gaze+ 2,433 windows with 4,663 units, and GTEA Gaze 113 windows with 173 units. Means are equal-weight means of the three datasets, and Action@1 is EPIC only.

\textbf{Intervals.} Intervals are 95\% clip-cluster bootstrap intervals with 10,000 draws; changes are paired by clip.

\section{Checkpoint selection}
\label{sec:s_select}
Checkpoints were selected on 1,931 clips from the evaluated cohorts: 1,076 EPIC clips and 855 GTEA Gaze+ windows. The full-cohort results in Table~\ref{tab:main} include these clips. Breakfast and MPII Cooking 2 were not used for selection, and the three additional training sources reuse the update counts selected for Charades. Table~\ref{tab:s_heldout} repeats Table~\ref{tab:main} without the selection clips. All five backbones still improve AND on every dataset; for example, Qwen3.5-4B on EPIC rises from 22.8 to 35.6.

\begin{table*}[!t]\centering\footnotesize
\begin{adjustbox}{max width=\linewidth}\begin{tabular}{l|rrrrrr|rrrrr|rrrrr}\toprule
 & \multicolumn{6}{c|}{EPIC-KITCHENS-100} & \multicolumn{5}{c|}{GTEA Gaze+} & \multicolumn{5}{c}{GTEA Gaze} \\
Model & PEDANTS & NLI & WUPS & UR9B & AND & Action@1 & PEDANTS & NLI & WUPS & UR9B & AND & PEDANTS & NLI & WUPS & UR9B & AND \\\midrule
Qwen3.5-35B-A3B & 54.2 & 37.6 & 55.9 & 48.4 & 30.4 & 25.3 & 67.3 & 41.0 & 63.9 & 59.3 & 35.0 & 67.5 & 36.7 & 60.5 & 42.5 & 32.6 \\
Qwen3.5-122B-A10B & 49.1 & 32.3 & 53.9 & 44.0 & 26.1 & 22.1 & 63.2 & 37.4 & 61.6 & 57.5 & 32.1 & 61.0 & 36.1 & 59.0 & 43.5 & 31.2 \\
\midrule
Qwen3.5-4B & 43.7 & 29.1 & 50.9 & 43.0 & 22.8 & 20.1 & 56.7 & 35.2 & 57.6 & 55.4 & 29.8 & 57.5 & 39.2 & 58.4 & 40.3 & 33.1 \\
Qwen3.5-4B + TICK & 53.1 & 46.0 & 53.9 & 56.6 & 35.6 & 27.9 & 66.1 & 51.0 & 63.7 & 63.7 & 42.7 & 73.9 & 52.1 & 69.2 & 56.7 & 48.6 \\
\midrule
Qwen3.5-9B & 50.6 & 32.6 & 55.1 & 44.9 & 26.4 & 23.4 & 61.4 & 35.1 & 61.0 & 54.0 & 30.4 & 58.6 & 35.8 & 58.6 & 43.1 & 30.3 \\
Qwen3.5-9B + TICK & 59.4 & 44.6 & 59.4 & 55.9 & 36.8 & 29.6 & 67.7 & 52.3 & 65.0 & 64.1 & 44.4 & 74.1 & 56.4 & 68.7 & 63.4 & 52.3 \\
\midrule
Qwen3.8-27B & 51.0 & 35.6 & 54.3 & 47.8 & 28.0 & 21.9 & 61.3 & 42.2 & 62.3 & 57.3 & 35.5 & 53.5 & 36.7 & 58.8 & 45.2 & 34.3 \\
Qwen3.8-27B + TICK & 52.7 & 47.3 & 52.6 & 57.4 & 36.9 & 24.3 & 64.3 & 50.0 & 65.0 & 62.6 & 42.6 & 69.0 & 53.4 & 64.7 & 59.0 & 50.2 \\
\midrule
MiMo-VL-7B-RL & 38.1 & 22.8 & 47.1 & 33.8 & 17.3 & 14.8 & 55.8 & 29.8 & 56.7 & 48.7 & 23.8 & 45.7 & 27.6 & 51.3 & 31.2 & 23.1 \\
MiMo-VL-7B-RL + TICK & 46.8 & 33.4 & 51.8 & 45.8 & 25.7 & 19.2 & 61.4 & 39.8 & 64.0 & 60.0 & 33.7 & 48.0 & 36.2 & 57.7 & 41.6 & 32.1 \\
\midrule
GLM-4.6V-Flash & 46.2 & 26.9 & 52.3 & 38.6 & 21.4 & 18.0 & 57.7 & 29.9 & 60.5 & 51.6 & 25.2 & 47.0 & 25.7 & 52.1 & 36.4 & 23.2 \\
GLM-4.6V-Flash + TICK & 54.4 & 32.9 & 56.3 & 41.8 & 25.6 & 18.3 & 65.6 & 42.1 & 66.6 & 55.4 & 34.0 & 65.5 & 38.9 & 62.2 & 41.4 & 35.2 \\
\bottomrule\end{tabular}\end{adjustbox}
\caption{Table~\ref{tab:main} on the evaluation subsets (the 1,931 selection clips of EPIC-KITCHENS-100 and GTEA Gaze+ removed). Same models, metrics and aggregation as Table~\ref{tab:main}; GTEA Gaze has no selection clips.}\label{tab:s_heldout}\end{table*}

\section{Per-dataset results with intervals}
\label{sec:s_ci}
Table~\ref{tab:s_ci} gives the Qwen3.5-4B results on each dataset's evaluation subset with 95\% intervals and the paired change from the frozen model. Every metric improves on every dataset with its interval above zero. The mean changes are PEDANTS $+$11.8 [9.0, 14.6], NLI $+$15.2 [12.3, 18.1] and AND $+$13.7 [10.8, 16.6], and EPIC Action@1 rises by 7.8 [7.0, 8.6] points.

\begin{table*}[!t]\centering\footnotesize
\begin{tabular}{llrrr}\toprule
Data & Metric & Frozen 4B & TICK & Change \\\midrule
EPIC & PEDANTS & 43.7 {\tiny[42.7, 44.7]} & 53.1 {\tiny[52.0, 54.1]} & $+$9.4 {\tiny[8.4, 10.4]} \\
 & NLI & 29.1 {\tiny[28.1, 30.0]} & 46.0 {\tiny[45.0, 47.0]} & $+$16.9 {\tiny[15.9, 17.9]} \\
 & UR9B & 43.0 {\tiny[41.9, 44.0]} & 56.6 {\tiny[55.6, 57.7]} & $+$13.7 {\tiny[12.6, 14.8]} \\
 & AND & 22.8 {\tiny[21.9, 23.7]} & 35.6 {\tiny[34.7, 36.6]} & $+$12.8 {\tiny[11.9, 13.8]} \\
 & WUPS & 50.9 {\tiny[50.4, 51.5]} & 53.9 {\tiny[53.4, 54.4]} & $+$2.9 {\tiny[2.5, 3.4]} \\
 & Action@1 & 20.1 {\tiny[19.3, 20.9]} & 27.9 {\tiny[27.0, 28.9]} & $+$7.8 {\tiny[7.0, 8.6]} \\
 & Verb@1 & 36.6 {\tiny[35.6, 37.7]} & 48.7 {\tiny[47.6, 49.7]} & $+$12.0 {\tiny[11.1, 12.9]} \\
 & Noun@1 & 34.1 {\tiny[33.1, 35.1]} & 44.3 {\tiny[43.3, 45.4]} & $+$10.2 {\tiny[9.3, 11.2]} \\
\midrule
GTEA Gaze+ & PEDANTS & 56.7 {\tiny[54.8, 58.6]} & 66.1 {\tiny[64.3, 67.9]} & $+$9.5 {\tiny[7.8, 11.2]} \\
 & NLI & 35.2 {\tiny[33.3, 37.1]} & 51.0 {\tiny[49.1, 52.8]} & $+$15.8 {\tiny[14.0, 17.5]} \\
 & UR9B & 55.4 {\tiny[53.5, 57.2]} & 63.7 {\tiny[61.9, 65.3]} & $+$8.3 {\tiny[6.5, 10.0]} \\
 & AND & 29.8 {\tiny[28.0, 31.6]} & 42.7 {\tiny[40.8, 44.5]} & $+$12.9 {\tiny[11.2, 14.6]} \\
 & WUPS & 57.6 {\tiny[56.6, 58.6]} & 63.7 {\tiny[62.9, 64.5]} & $+$6.1 {\tiny[5.2, 7.0]} \\
\midrule
GTEA Gaze & PEDANTS & 57.5 {\tiny[48.1, 66.6]} & 73.9 {\tiny[65.7, 81.5]} & $+$16.4 {\tiny[8.3, 24.5]} \\
 & NLI & 39.2 {\tiny[30.2, 48.2]} & 52.1 {\tiny[43.3, 60.7]} & $+$12.9 {\tiny[4.6, 21.4]} \\
 & UR9B & 40.3 {\tiny[31.4, 49.3]} & 56.7 {\tiny[47.9, 65.2]} & $+$16.5 {\tiny[6.2, 26.5]} \\
 & AND & 33.1 {\tiny[24.4, 42.0]} & 48.6 {\tiny[39.8, 57.1]} & $+$15.5 {\tiny[7.0, 24.1]} \\
 & WUPS & 58.4 {\tiny[52.6, 64.2]} & 69.2 {\tiny[64.3, 73.9]} & $+$10.8 {\tiny[6.8, 15.0]} \\
\midrule
Mean & PEDANTS & 52.6 {\tiny[49.4, 55.7]} & 64.4 {\tiny[61.6, 67.0]} & $+$11.8 {\tiny[9.0, 14.6]} \\
 & NLI & 34.5 {\tiny[31.4, 37.6]} & 49.7 {\tiny[46.6, 52.6]} & $+$15.2 {\tiny[12.3, 18.1]} \\
 & UR9B & 46.2 {\tiny[43.1, 49.2]} & 59.0 {\tiny[56.0, 61.9]} & $+$12.8 {\tiny[9.3, 16.2]} \\
 & AND & 28.6 {\tiny[25.6, 31.6]} & 42.3 {\tiny[39.3, 45.2]} & $+$13.7 {\tiny[10.8, 16.6]} \\
 & WUPS & 55.6 {\tiny[53.7, 57.6]} & 62.3 {\tiny[60.6, 63.9]} & $+$6.6 {\tiny[5.2, 8.1]} \\
\bottomrule\end{tabular}
\caption{Qwen3.5-4B before and after TICK on the evaluation subsets, with 95\% clip-cluster bootstrap intervals (10,000 draws); the change is paired by clip. Mean is the equal-weight mean of the three datasets. Verb, noun and action accuracy use the official EPIC classes.}\label{tab:s_ci}\end{table*}

\section{Answer-length matching}
\label{sec:s_len}
Most frozen 4B answers have two words (72\% on EPIC), while most TICK answers have three or four (94\%). Table~\ref{tab:s_len} reweights each system's answers to one common length distribution, the pooled distribution of the three compared systems, so that a difference in length cannot explain a difference in score; lengths above six words count as six. PEDANTS rises with answer length within a single system, while the official Action@1 does not: for the frozen 4B on EPIC, PEDANTS is 40.4, 54.4 and 58.0 for two-, three- and four-word answers, and Action@1 is 20.3, 23.4 and 17.5. After matching, the PEDANTS difference between TICK and the frozen model is $-$1.1 on EPIC and $+$0.6 on GTEA Gaze+, while NLI, UR9B and AND remain higher for TICK on both datasets (NLI by 18.0 and 12.9 points) and Action@1 remains 10.2 points higher on EPIC. The PEDANTS gain therefore reflects that metric's preference for longer answers, whereas the other measures, including the judge-free Action@1, show better recognition.

\begin{table}[!tb]\centering\footnotesize
\begin{adjustbox}{max width=\linewidth}\begin{tabular}{llrrrrr}\toprule
Data & System & PEDANTS & NLI & UR9B & AND & Action@1 \\\midrule
EPIC & Frozen 4B, as answered & 44.1 & 29.2 & 43.1 & 22.9 & 20.2 \\
EPIC & Frozen 4B, length-matched & 51.8 & 32.5 & 49.5 & 26.0 & 20.5 \\
EPIC & TICK, as answered & 53.0 & 45.8 & 56.7 & 35.5 & 28.1 \\
EPIC & TICK, length-matched & 50.7 & 50.5 & 57.2 & 37.3 & 30.7 \\
EPIC & Frozen 35B-A3B, as answered & 54.4 & 37.6 & 48.4 & 30.5 & 25.5 \\
EPIC & Frozen 35B-A3B, length-matched & 54.8 & 38.8 & 49.6 & 31.8 & 26.8 \\
\midrule
Gaze+ & Frozen 4B, as answered & 55.7 & 34.2 & 53.7 & 28.9 & -- \\
Gaze+ & Frozen 4B, length-matched & 58.1 & 33.7 & 54.5 & 28.1 & -- \\
Gaze+ & TICK, as answered & 65.7 & 50.1 & 62.1 & 41.5 & -- \\
Gaze+ & TICK, length-matched & 58.7 & 46.6 & 57.0 & 38.8 & -- \\
Gaze+ & Frozen 35B-A3B, as answered & 65.9 & 39.7 & 57.4 & 33.7 & -- \\
Gaze+ & Frozen 35B-A3B, length-matched & 66.2 & 39.4 & 57.4 & 33.4 & -- \\
\bottomrule\end{tabular}\end{adjustbox}
\caption{Metrics as answered and after matching answer length, full EPIC and GTEA Gaze+ cohorts.}\label{tab:s_len}\end{table}

\section{Other recognition protocols, full results}
\label{sec:s_probres}
Table~\ref{tab:s_probres} gives the per-dataset ProbRes L1/L2 WUPS and TAG results behind the averages of Table~\ref{tab:robust}. For the Charades-trained model, WUPS rises in all 6 ProbRes settings, by up to 9.0 points (L1, GTEA Gaze). ProbRes L1 activity accuracy also rises on all three datasets (EPIC 15.9 to 18.3, GTEA Gaze 40.0 to 51.9, GTEA Gaze+ 26.3 to 29.9), so all nine Charades settings improve. For the other three training sources, WUPS rises in 17 of 18 settings; the one decrease (EgoLife, L2 GTEA Gaze+, $-$0.4) has an interval spanning zero. TAG, which supplies the candidate activities, improves for every source: EPIC top-1 by 2.5 to 4.5 points and EGTEA mean-class accuracy by 2.0 to 3.1 points.

\begin{table*}[t]\centering\footnotesize
\begin{adjustbox}{max width=\linewidth}\begin{tabular}{llrrrrr}\toprule
Protocol & Dataset & Frozen 4B & Charades & Charades-Ego & ActivityNet & EgoLife \\\midrule
\multicolumn{7}{@{}l}{\textit{ProbRes, WUPS}}\\
L1 & EPIC & 54.5 & $+$2.5 {\tiny[1.8, 3.2]} & $+$1.6 {\tiny[1.0, 2.2]} & $+$2.6 {\tiny[1.9, 3.2]} & $+$1.2 {\tiny[0.4, 2.1]} \\
L1 & GTEA Gaze & 67.3 & $+$9.0 {\tiny[7.5, 11.0]} & $+$4.0 {\tiny[1.8, 6.1]} & $+$7.7 {\tiny[4.4, 11.4]} & $+$3.8 {\tiny[2.0, 5.3]} \\
L1 & GTEA Gaze+ & 68.3 & $+$1.5 {\tiny[0.7, 2.4]} & $+$0.9 {\tiny[0.0, 1.7]} & $+$0.9 {\tiny[0.0, 1.8]} & $+$0.5 {\tiny[$-$0.5, 1.5]} \\
L2 & EPIC & 44.6 & $+$3.7 {\tiny[3.2, 4.2]} & $+$2.0 {\tiny[1.5, 2.4]} & $+$3.9 {\tiny[3.4, 4.3]} & $+$1.6 {\tiny[1.2, 2.0]} \\
L2 & GTEA Gaze & 56.1 & $+$5.7 {\tiny[2.8, 7.1]} & $+$4.7 {\tiny[1.2, 6.2]} & $+$5.2 {\tiny[3.8, 7.2]} & $+$6.0 {\tiny[5.3, 7.0]} \\
L2 & GTEA Gaze+ & 59.5 & $+$1.5 {\tiny[0.7, 2.2]} & $+$0.2 {\tiny[$-$0.4, 0.9]} & $+$2.4 {\tiny[1.5, 3.2]} & $-$0.4 {\tiny[$-$1.3, 0.5]} \\
\midrule\multicolumn{7}{@{}l}{\textit{TAG (candidate activities supplied)}}\\
TAG & EPIC-KITCHENS, top-1 & 20.9 & $+$4.5 {\tiny[3.8, 5.2]} & $+$2.5 {\tiny[1.9, 3.1]} & $+$3.3 {\tiny[2.6, 3.9]} & $+$3.9 {\tiny[3.1, 4.6]} \\
TAG & EGTEA, top-1 & 56.1 & $+$2.7 {\tiny[1.0, 4.2]} & $+$2.2 {\tiny[0.9, 3.6]} & $+$2.2 {\tiny[0.8, 3.7]} & $+$2.3 {\tiny[0.9, 3.6]} \\
TAG & EGTEA, mean class & 46.4 & $+$3.0 & $+$2.0 & $+$2.2 & $+$3.1 \\
\bottomrule\end{tabular}\end{adjustbox}
\caption{ProbRes L1/L2 WUPS per dataset and TAG accuracy for frozen Qwen3.5-4B (absolute) and a separate TICK model per unlabeled training source (point gains over frozen). Gains are differences of the rounded scores, as in Table~\ref{tab:robust}; brackets: 95\% paired bootstrap intervals. ProbRes units: EPIC 9,668, GTEA Gaze 171, GTEA Gaze+ 6,348; TAG: EPIC 9,668 and EGTEA 2,022 clips. The EGTEA mean-class column has no stored interval.}\label{tab:s_probres}\end{table*}

\section{Temporal tasks and general capabilities}
\label{sec:s_transfer}
\textbf{Per-source temporal results.} Table~\ref{tab:s_temporal} gives the six temporal results of Table~\ref{tab:robust} for each training source with intervals. Of the 24 results, 22 rise, one is unchanged (Charades-Ego, TVBench motion) and one drops by 0.5 points (EgoLife, MVBench state change); 11 intervals exclude zero, all of them gains. TempCompass state-change gains are 3.7 to 5.6 points across the four sources, and the arrow-of-time gains on AoTBench (1.9 to 2.8 points) all have intervals above zero.

\begin{table*}[t]\centering\footnotesize
\begin{adjustbox}{max width=\linewidth}\begin{tabular}{lrrrrrr}\toprule
Benchmark (subset) & $n$ & Frozen 4B & Charades & Charades-Ego & ActivityNet & EgoLife \\\midrule
TempCompass (state change) & 1,024 & 71.3 & $+$5.6 {\tiny[3.4, 7.8]} & $+$5.0 {\tiny[2.7, 7.2]} & $+$4.7 {\tiny[2.6, 6.8]} & $+$3.7 {\tiny[1.8, 5.7]} \\
MVBench (state change) & 400 & 62.8 & $+$1.2 {\tiny[$-$0.8, 3.5]} & $+$0.2 {\tiny[$-$2.0, 2.5]} & $+$0.2 {\tiny[$-$2.0, 2.5]} & $-$0.5 {\tiny[$-$2.8, 1.8]} \\
TempCompass (motion) & 2,301 & 57.3 & $+$2.5 {\tiny[0.4, 4.8]} & $+$0.7 {\tiny[$-$1.5, 2.9]} & $+$2.1 {\tiny[0.2, 4.1]} & $+$0.9 {\tiny[$-$0.9, 2.9]} \\
MVBench (motion) & 200 & 50.0 & $+$4.5 {\tiny[0.5, 8.5]} & $+$2.5 {\tiny[$-$2.0, 6.5]} & $+$2.5 {\tiny[$-$0.5, 6.0]} & $+$3.0 {\tiny[$-$0.5, 6.5]} \\
TVBench (motion) & 232 & 75.9 & $+$2.5 {\tiny[$-$0.4, 5.6]} & 0.0 {\tiny[$-$2.6, 2.2]} & $+$0.4 {\tiny[$-$1.3, 2.2]} & $+$0.8 {\tiny[$-$1.3, 3.0]} \\
AoTBench (arrow of time) & 6,428 & 57.7 & $+$2.3 {\tiny[1.1, 3.4]} & $+$1.9 {\tiny[0.8, 2.9]} & $+$2.8 {\tiny[1.6, 3.8]} & $+$1.9 {\tiny[0.8, 3.0]} \\
\bottomrule\end{tabular}\end{adjustbox}
\caption{Temporal-task accuracy for frozen Qwen3.5-4B (absolute) and the TICK model of each unlabeled training source (point gains). Same item pools and scoring as Table~\ref{tab:robust}; gains are differences of the rounded scores. Brackets: 95\% paired bootstrap intervals, resampling videos (10,000 draws).}\label{tab:s_temporal}\end{table*}

\textbf{Whole benchmarks.} Table~\ref{tab:s_whole} gives whole-benchmark results for frozen Qwen3.5-4B and the Charades-trained model, each pair evaluated with the same engine, prompts and frames. MMBench, POPE and MMLU change by at most 0.1 points, and Video-MME, GQA, TextVQA and NoCaps change by less than 1 point. Whole-benchmark temporal gains are smaller than the subset gains in Table~\ref{tab:s_temporal}, which select the state-change, motion and arrow-of-time items.

\begin{table}[!tb]\centering\footnotesize
\begin{adjustbox}{max width=\linewidth}\begin{tabular}{lrrrl}\toprule
Benchmark & $n$ & Frozen & TICK & Change [95\% CI] \\\midrule
\multicolumn{5}{@{}l}{\textit{Temporal understanding}} \\
TempCompass, multiple choice & 1,580 & 69.5 & 71.8 & $+$2.3 [$+$0.1, $+$4.6] \\
TempCompass, yes/no & 2,453 & 69.8 & 72.7 & $+$3.0 [$+$1.3, $+$4.6] \\
TempCompass, caption matching & 1,503 & 76.8 & 79.1 & $+$2.3 [$+$0.2, $+$4.5] \\
MVBench & 3,800 & 61.3 & 61.6 & $+$0.3 [$-$0.5, $+$1.2] \\
TVBench & 2,205 & 54.9 & 55.1 & $+$0.1 [$-$1.1, $+$1.3] \\
AoTBench & 6,428 & 57.7 & 60.0 & $+$2.3 [$+$1.1, $+$3.4] \\
Video-MME & 2,700 & 60.5 & 61.3 & $+$0.8 [$-$0.8, $+$2.4] \\
\midrule
\multicolumn{5}{@{}l}{\textit{Image description}} \\
NoCaps (CIDEr) & 4,500 & 29.6 & 30.4 & $+$0.8 [$+$0.1, $+$1.5] \\
\midrule
\multicolumn{5}{@{}l}{\textit{General capability}} \\
MMBench (circular) & 1,164 & 83.1 & 83.0 & $-$0.1 [$-$0.9, $+$0.7] \\
POPE (F1) & 9,000 & 88.7 & 88.8 & $+$0.0 [$-$0.3, $+$0.3] \\
MMLU & 14,042 & 73.0 & 73.0 & $+$0.1 [$-$0.1, $+$0.3] \\
GQA & 12,578 & 60.7 & 60.9 & $+$0.1 [$-$0.4, $+$0.6] \\
TextVQA & 5,000 & 83.1 & 83.0 & $-$0.1 [$-$0.6, $+$0.4] \\
\bottomrule\end{tabular}\end{adjustbox}
\caption{Whole-benchmark results for frozen Qwen3.5-4B and TICK (Charades). Accuracy unless noted; NoCaps CIDEr $\times$100. Changes are computed before rounding; intervals from 10,000 paired bootstrap draws.}\label{tab:s_whole}\end{table}

\section{Additional controls}
\label{sec:s_controls}
\textbf{Prompting the frozen model.} Table~\ref{tab:s_prompt} asks the frozen model for the kind of answer TICK gives. The granularity prompt asks for the single action in the clip as a 2--5 word verb--object phrase, with examples. The context prompt gives the frozen model the same 2-s before and after frames that the Sharpening critic sees and asks about the middle segment. Both prompts help the frozen model (58.5 and 60.1 PEDANTS) but stay below TICK (64.4), by 2.9 to 10.1 points on every metric with intervals below zero.

\begin{table*}[!t]\centering\footnotesize
\begin{tabular}{lrrrrrr}\toprule
Qwen3.5-4B & PEDANTS & NLI & UR9B & AND & WUPS & Action@1 \\\midrule
Frozen, standard prompt & 52.6 & 34.5 & 46.2 & 28.6 & 55.6 & 20.1 \\
Frozen, granularity prompt & 58.5 & 40.2 & 54.1 & 34.4 & 59.3 & 23.9 \\
Frozen, critic context in prompt & 60.1 & 39.6 & 51.9 & 33.0 & 58.9 & 24.1 \\
TICK & 64.4 & 49.7 & 59.0 & 42.3 & 62.3 & 27.9 \\
\midrule
Frozen, granularity prompt vs.\ TICK & $-$5.8 & $-$9.5 & $-$4.9 & $-$8.0 & $-$2.9 & $-$4.0 \\
\quad 95\% interval & [$-$8.3, $-$3.5] & [$-$12.4, $-$6.6] & [$-$7.8, $-$1.9] & [$-$10.7, $-$5.2] & [$-$4.1, $-$1.8] & [$-$4.7, $-$3.3] \\
Frozen, critic context in prompt vs.\ TICK & $-$4.3 & $-$10.1 & $-$7.1 & $-$9.3 & $-$3.3 & $-$3.8 \\
\quad 95\% interval & [$-$6.9, $-$1.6] & [$-$12.8, $-$7.4] & [$-$10.5, $-$3.8] & [$-$11.8, $-$6.9] & [$-$4.7, $-$2.0] & [$-$4.7, $-$2.9] \\
\bottomrule\end{tabular}
\caption{Prompting the frozen model for TICK-style answers, evaluation subsets. Mean of three datasets; Action@1 is EPIC only.}\label{tab:s_prompt}\end{table*}

\textbf{Reward controls.} Table~\ref{tab:s_reward} changes one part of the Focusing reward at a time and compares with the Focusing checkpoint. Dropping the highest-scoring negative and including the reversed clip each add 1.5 to 2.6 points. A reward for answer form alone and a random reward, both with the same answer-form guard and number of updates, land 7.4 and 4.9 PEDANTS points below the real Focusing stage, so the gain does not come from enforcing short verb--object answers or from policy updates without visual feedback.

\textbf{Majority voting.} Voting over eight frozen-model samples, counting answers that are equal after the metrics' normalization, is 16.2 PEDANTS points below TICK and falls below even its own greedy answer (PEDANTS $-$4.4 [$-$6.5, $-$2.5], NLI $-$3.6 [$-$5.6, $-$1.9]). The samples rarely agree: on average the most common answer covers 33\% of the eight, so the vote often selects a single temperature sample.

\begin{table}[!tb]\centering\footnotesize
\begin{adjustbox}{max width=\linewidth}\begin{tabular}{lrrrr}\toprule
Removed / replaced & PEDANTS & NLI & WUPS & UR9B \\\midrule
Focusing checkpoint (absolute) & 62.5 & 44.8 & 61.7 & 53.5 \\
TICK (absolute) & 64.4 & 49.7 & 62.3 & 59.0 \\
\midrule\multicolumn{5}{@{}l}{\textit{Focusing reward (vs.\ Focusing checkpoint)}}\\
\quad w/o drop-closest negative & $-$1.7 & $-$2.6 & $-$1.5 & $-$2.3 \\
\quad w/o reversed-clip negative & $-$2.3 & $-$2.3 & $-$1.7 & $-$2.2 \\
\quad form-only reward & $-$7.4 & $-$9.4 & $-$4.0 & $-$4.8 \\
\quad random reward & $-$4.9 & $-$7.7 & $-$3.0 & $-$4.8 \\
\midrule\multicolumn{5}{@{}l}{\textit{No training (vs.\ TICK)}}\\
\quad frozen, majority vote over 8 samples & $-$16.2 & $-$18.8 & $-$8.8 & $-$16.6 \\
\bottomrule\end{tabular}\end{adjustbox}
\caption{Reward controls for Qwen3.5-4B, evaluation subsets. Point changes from each named reference, mean of three datasets.}\label{tab:s_reward}\end{table}

\textbf{Frame reliance.} For each window of the evaluation subsets we score each model's own answer under the real frames and under 12 gray frames of the same size. Real frames raise the likelihood of TICK's answers by 2.1 nats per token more than they raise the likelihood of the frozen model's answers, on every dataset (Table~\ref{tab:s_rel}). TICK's answers therefore depend more on the visual input, not less.

\begin{table}[!tb]\centering\footnotesize
\begin{adjustbox}{max width=\linewidth}\begin{tabular}{lrrrr}\toprule
Model & EPIC & Gaze+ & Gaze & Mean \\\midrule
Frozen 4B & 3.09 & 3.21 & 2.87 & 3.05 \\
TICK & 5.14 & 5.38 & 5.01 & 5.18 \\
TICK $-$ frozen & $+$2.06 & $+$2.17 & $+$2.14 & $+$2.12 \\
\quad 95\% interval & [2.03, 2.08] & [2.12, 2.22] & [1.80, 2.42] & [2.01, 2.22] \\
\bottomrule\end{tabular}\end{adjustbox}
\caption{Log-likelihood gain of each model's own answer from real over gray frames, nats per answer token, evaluation subsets (8,592 / 2,433 / 113 windows).}\label{tab:s_rel}\end{table}

\section{Alternative rewards and policy learning}
\label{sec:s_alt}
Table~\ref{tab:s_alt} compares TICK with a different reward and with ways of using the same rewards without reinforcement learning. An EvoGround-style temporal-grounding reward in place of the Focusing reward is 10.8 PEDANTS and 12.5 NLI points below Focusing. Reranking eight frozen-model answers with the Focusing likelihood or the Sharpening critic is 16.5 and 11.5 PEDANTS points below TICK. Best-of-$N$ supervised fine-tuning, which fine-tunes on the highest-reward of the model's own samples, is 9.1 points below TICK with the Focusing reward alone and 3.7 points below with both stages, and NLI stays 8.9 points lower even with both stages. Selecting or imitating high-reward answers therefore does not recover the gain of learning the generation policy from the comparative rewards.

\begin{table}[!tb]\centering\footnotesize
\begin{adjustbox}{max width=\linewidth}\begin{tabular}{lrrr}\toprule
Comparison & PEDANTS & NLI & UR9B \\\midrule
Focusing checkpoint (absolute) & 62.5 & 44.8 & 53.5 \\
TICK (absolute) & 64.4 & 49.7 & 59.0 \\
\midrule\multicolumn{4}{@{}l}{\textit{Reward (vs.\ Focusing checkpoint)}}\\
\quad EvoGround-style reward & $-$10.8 & $-$12.5 & $-$8.6 \\
\midrule\multicolumn{4}{@{}l}{\textit{No RL (vs.\ TICK)}}\\
\quad frozen + best-of-8 rerank, Focusing likelihood & $-$16.5 & $-$18.9 & $-$17.0 \\
\quad frozen + best-of-8 rerank, Sharpening critic & $-$11.5 & $-$14.1 & $-$11.1 \\
\quad best-of-$N$ + SFT, Focusing reward & $-$9.1 & $-$12.7 & $-$11.9 \\
\quad best-of-$N$ + SFT, both stages & $-$3.7 & $-$8.9 & $-$8.1 \\
\bottomrule\end{tabular}\end{adjustbox}
\caption{Alternative rewards and policy learning for Qwen3.5-4B, evaluation subsets. Point changes from each named reference, mean of three datasets.}\label{tab:s_alt}\end{table}

\section{Label supervision}
\label{sec:s_label}
\begin{table*}[!t]\centering\footnotesize
\begin{tabular}{lrrrrr}\toprule
Metric & Frozen 4B & SFT on labels & RL, label reward & TICK (no labels) & RL, label reward $-$ frozen \\\midrule
PEDANTS & 52.6 & 30.8 & 43.6 & 64.4 & $-$9.0 [$-$12.3, $-$5.9] \\
NLI & 34.5 & 12.1 & 22.5 & 49.7 & $-$12.0 [$-$14.9, $-$9.2] \\
UR9B & 46.2 & 28.6 & 40.5 & 59.0 & $-$5.7 [$-$8.8, $-$2.4] \\
AND & 28.6 & 10.3 & 18.5 & 42.3 & $-$10.1 [$-$12.7, $-$7.6] \\
WUPS & 55.6 & 51.8 & 54.4 & 62.3 & $-$1.2 [$-$2.6, 0.1] \\
Action@1 & 20.1 & 9.8 & 13.1 & 27.9 & $-$7.0 [$-$7.7, $-$6.3] \\
\midrule
Distinct EPIC answers & 1,732 & 312 & 819 & 4,419 & \\
\bottomrule\end{tabular}
\caption{Training on the Charades labels of the same videos with the TICK budget, Qwen3.5-4B, evaluation subsets. Mean of three datasets with 95\% intervals; Action@1 and distinct answers are EPIC only (8,592 windows).}\label{tab:s_label}\end{table*}
Both label baselines train Qwen3.5-4B on the same Charades windows, in the same order and batches, with the same LoRA settings, optimizer and number of updates as TICK (50 + 70). Only the training signal differs (Table~\ref{tab:s_label}).

\textbf{Supervised fine-tuning on labels.} Each window's target is the Charades action label that overlaps it most. The model collapses to a Charades-style vocabulary: on the EPIC evaluation subset (8,592 windows) it gives 312 distinct answers, against 1,732 for the frozen model and 4,419 for TICK; on GTEA Gaze+ the counts are 194, 568 and 1,214. It scores 30.8 PEDANTS against the frozen model's 52.6. This follows from what the labels describe. In the Charades training set an annotated action lasts 12.9\,s on average (median 9.0\,s) and only 3.1\% last 4\,s or less, so one label usually spans several TICK windows; 85 of the 157 classes name a generic object or place (``something'', ``somewhere'') or merge two objects (``Holding a phone/camera'').

\textbf{RL with a label reward.} GRPO keeps TICK's sampling, answer-form guard ($-3$) and two-stage schedule, and replaces the reward with label agreement: the maximum, over the Charades actions that overlap the window, of a learned answer-matching model's probability that the answer is equivalent to the label. This matching model is not one of the evaluation judges. Windows with no overlapping action (19 of 400 in Stage~1 and 75 of 1,120 in Stage~2) give every sample reward 0. The run ends 9.0 PEDANTS points below the frozen model and 20.8 below TICK. The label reward pulls answers toward the Charades vocabulary: it gives 819 distinct EPIC answers, and the two most common, ``wash dish'' and ``hold cup'', cover 868 and 445 of the 8,592 windows. With the same videos, model, updates and answer-form guard, learning toward the human labels of the training videos lowers open-world recognition on the test datasets, while TICK's label-free rewards raise it.

\section{Run-to-run variation}
\label{sec:s_seed}
We repeat the full two-stage training for Qwen3.5-4B with new seeds for sampling and data order in both stages (Table~\ref{tab:s_seed}). Run 2 improves over the frozen model on every metric, by 5.4 to 13.8 points with all intervals above zero, and lies within 2.2 points of run 1.

\begin{table}[!tb]\centering\footnotesize
\begin{adjustbox}{max width=\linewidth}\begin{tabular}{lrrrrr}\toprule
Metric & Frozen & Run 1 & Run 2 & Run 2 $-$ frozen & Run 2 $-$ run 1 \\\midrule
PEDANTS & 52.6 & 64.4 & 63.1 & $+$10.5 [8.3, 12.8] & $-$1.3 [$-$3.0, 0.4] \\
NLI & 34.5 & 49.7 & 48.3 & $+$13.8 [11.6, 16.2] & $-$1.4 [$-$3.5, 0.7] \\
UR9B & 46.2 & 59.0 & 56.8 & $+$10.6 [8.0, 13.3] & $-$2.2 [$-$4.7, 0.3] \\
AND & 28.6 & 42.3 & 40.9 & $+$12.3 [10.2, 14.6] & $-$1.4 [$-$3.5, 0.7] \\
WUPS & 55.6 & 62.3 & 61.1 & $+$5.4 [4.2, 6.6] & $-$1.2 [$-$2.1, $-$0.3] \\
Action@1 & 20.1 & 27.9 & 27.2 & $+$7.2 [6.3, 7.9] & $-$0.7 [$-$1.2, $-$0.1] \\
\bottomrule\end{tabular}\end{adjustbox}
\caption{Two independent training runs of TICK for Qwen3.5-4B, evaluation subsets. Mean of three datasets with 95\% intervals; Action@1 is EPIC only.}\label{tab:s_seed}\end{table}

\begin{table*}[t]\centering\footnotesize
\begin{adjustbox}{max width=\linewidth}\begin{tabular}{l|rrrr|rrrrrr}\toprule
 & \multicolumn{4}{c|}{Answer fit, brief EPIC actions (5,824 clips, 137 videos)} & \multicolumn{6}{c}{Answer location, all EPIC clips (9,668)} \\
Qwen3.5-4B & Activity only & Object & Verb & Verb and object & This segment & Near & Far & Wrong moment & No segment & No class \\\midrule
Frozen & 38.7 {\tiny[33.9, 43.3]} & 31.2 {\tiny[28.9, 33.7]} & 25.3 {\tiny[21.8, 29.0]} & 15.4 {\tiny[13.0, 18.0]} & 20.2 & 9.6 & 17.0 & 26.6 & 49.2 & 4.0 \\
After Focusing & 24.7 {\tiny[21.3, 28.1]} & 40.2 {\tiny[38.2, 42.2]} & 32.4 {\tiny[29.2, 35.7]} & 19.6 {\tiny[17.2, 22.1]} & 23.7 & 9.2 & 12.4 & 21.6 & 51.1 & 3.6 \\
TICK (after Sharpening) & 14.1 {\tiny[11.7, 16.4]} & 42.9 {\tiny[40.8, 45.1]} & 48.6 {\tiny[45.5, 51.7]} & 26.9 {\tiny[24.3, 29.6]} & 27.2 & 6.9 & 12.1 & 19.0 & 48.2 & 5.6 \\
\bottomrule\end{tabular}\end{adjustbox}
\caption{What the two stages change, in \% of clips, using the official EPIC verb and noun classes (no judge). Left: clips whose reference verb class has a median duration of at most 2\,s; 95\% intervals resample videos (2,000 draws). Right: where the answer\'s verb and noun classes occur among the annotated segments of the same video. Wrong moment = near + far.}\label{tab:s_mech}\end{table*}

\begin{table}[!tb]\centering\footnotesize
\begin{adjustbox}{max width=\linewidth}\begin{tabular}{llrrrrr}\toprule
 & & \multicolumn{3}{c}{Egocentric test} & \multicolumn{2}{c}{Exocentric test} \\\cmidrule(lr){3-5}\cmidrule(lr){6-7}
Training source & Data & EPIC & GTEA Gaze+ & GTEA Gaze & Breakfast & MPII Cooking 2 \\\midrule
Charades & clean, exo & 7.7 / 0.6 & 4.5 / 0.5 & 11.6 / 1.2 & 6.6 / 0.7 & 2.6 / 1.3 \\
Charades-Ego & clean, ego & 5.2 / 0.7 & 3.7 / 0.6 & 8.7 / 0.0 & 5.4 / 0.7 & 1.9 / 1.2 \\
ActivityNet & noisy, exo & 7.3 / 1.2 & 4.3 / 0.9 & 8.7 / 1.7 & 4.4 / 1.0 & 2.5 / 1.8 \\
EgoLife & noisy, ego & 6.2 / 1.6 & 4.1 / 0.8 & 5.2 / 0.0 & 6.7 / 0.3 & 3.3 / 1.5 \\
\midrule Units & & 8,592 & 4,663 & 173 & 8,449 & 2,081 \\
\bottomrule\end{tabular}\end{adjustbox}
\caption{How often the answer flips between the frozen Qwen3.5-4B and the TICK model of each unlabeled training source, in \% of scoring units. Left of the slash: all three judges (PEDANTS, NLI, UR9B) reject the frozen answer and accept TICK\textquotesingle s. Right: the reverse. Egocentric tests use the evaluation subsets; exocentric tests use all units. Same stored judge outputs as Table~\ref{tab:robust}.}\label{tab:s_flips}\end{table}

\begin{figure*}[!t]\centering\footnotesize\setlength{\tabcolsep}{3pt}
\begin{tabular}{@{}p{0.11\textwidth}p{0.435\textwidth}p{0.435\textwidth}@{}}
\textbf{Charades}\newline{\scriptsize clean, exo} & \includegraphics[width=\linewidth,height=1.42cm,keepaspectratio]{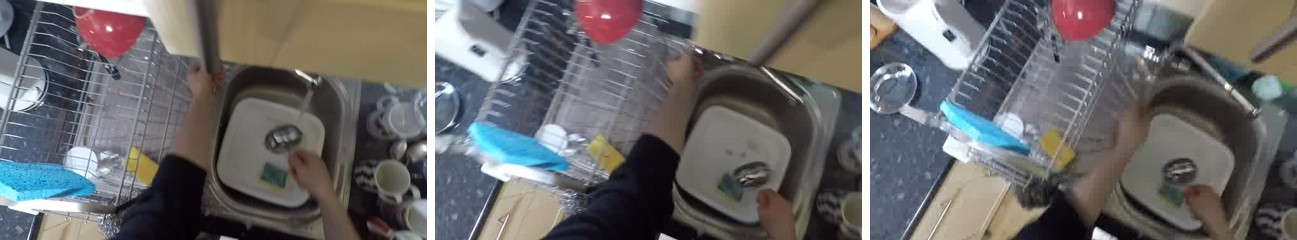}\newline{\scriptsize\textit{EPIC}\quad Reference: \textbf{turn off tap}}\newline{\scriptsize Frozen: \textcolor{wrongred}{wash dish $\times$}\quad TICK: \textcolor{rightgreen}{turn off faucet \checkmark}} & \includegraphics[width=\linewidth,height=1.42cm,keepaspectratio]{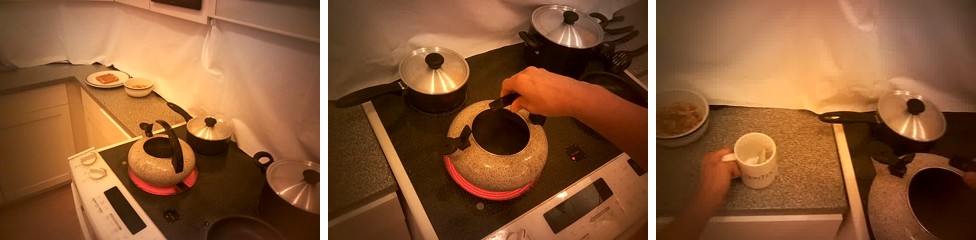}\newline{\scriptsize\textit{GTEA Gaze+}\quad Reference: \textbf{take kettle}}\newline{\scriptsize Frozen: \textcolor{wrongred}{pour tea $\times$}\quad TICK: \textcolor{rightgreen}{grab hot kettle \checkmark}} \\[4pt]
\textbf{Charades-Ego}\newline{\scriptsize clean, ego} & \includegraphics[width=\linewidth,height=1.42cm,keepaspectratio]{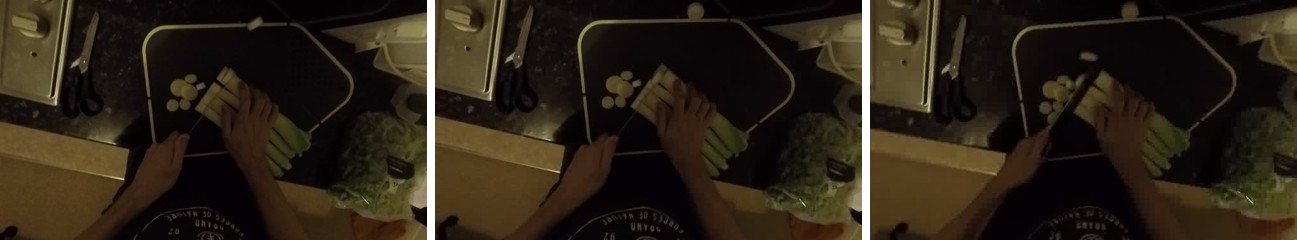}\newline{\scriptsize\textit{EPIC}\quad Reference: \textbf{cut leek}}\newline{\scriptsize Frozen: \textcolor{wrongred}{slice celery $\times$}\quad TICK: \textcolor{rightgreen}{slice leek \checkmark}} & \includegraphics[width=\linewidth,height=1.42cm,keepaspectratio]{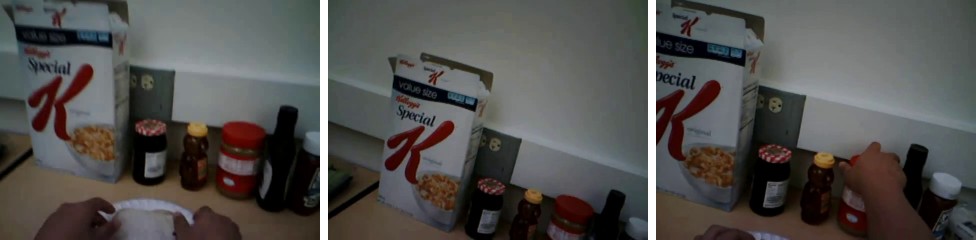}\newline{\scriptsize\textit{GTEA Gaze}\quad Reference: \textbf{take peanut butter}}\newline{\scriptsize Frozen: \textcolor{wrongred}{make sandwich $\times$}\quad TICK: \textcolor{rightgreen}{grab peanut butter \checkmark}} \\[4pt]
\textbf{ActivityNet}\newline{\scriptsize noisy, exo} & \includegraphics[width=\linewidth,height=1.42cm,keepaspectratio]{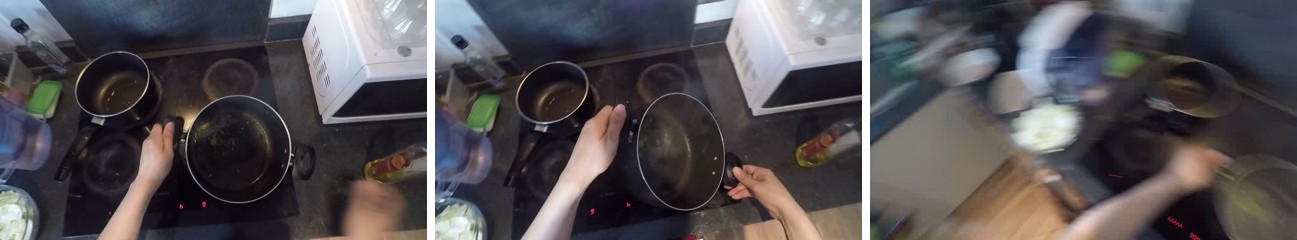}\newline{\scriptsize\textit{EPIC}\quad Reference: \textbf{shake pot}}\newline{\scriptsize Frozen: \textcolor{wrongred}{stir food $\times$}\quad TICK: \textcolor{rightgreen}{shake pot \checkmark}} & \includegraphics[width=\linewidth,height=1.42cm,keepaspectratio]{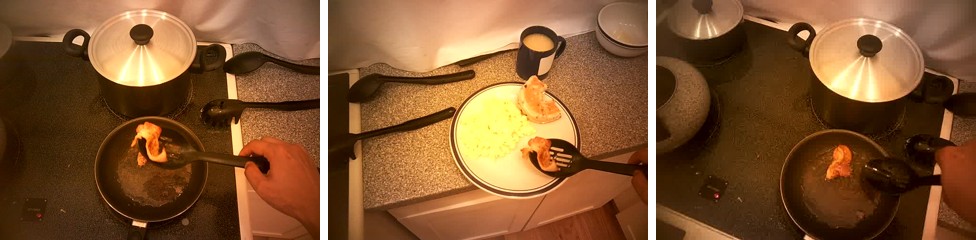}\newline{\scriptsize\textit{GTEA Gaze+}\quad Reference: \textbf{transfer bacon}}\newline{\scriptsize Frozen: \textcolor{wrongred}{cook food $\times$}\quad TICK: \textcolor{rightgreen}{remove bacon from pan \checkmark}} \\[4pt]
\textbf{EgoLife}\newline{\scriptsize noisy, ego} & \includegraphics[width=\linewidth,height=1.42cm,keepaspectratio]{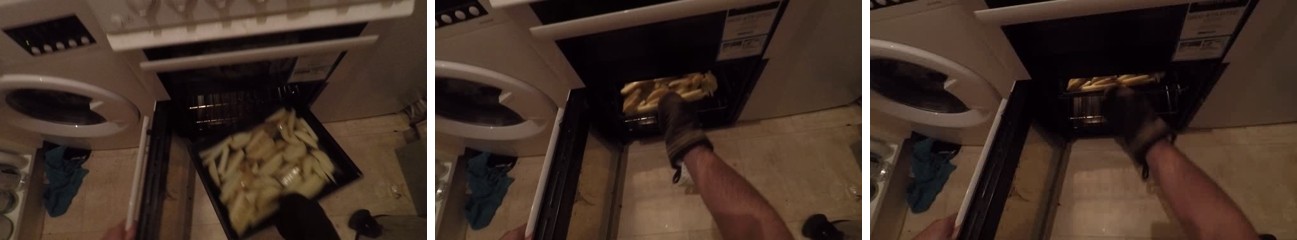}\newline{\scriptsize\textit{EPIC}\quad Reference: \textbf{insert tray}}\newline{\scriptsize Frozen: \textcolor{wrongred}{put potato in oven $\times$}\quad TICK: \textcolor{rightgreen}{place tray in oven \checkmark}} & \includegraphics[width=\linewidth,height=1.42cm,keepaspectratio]{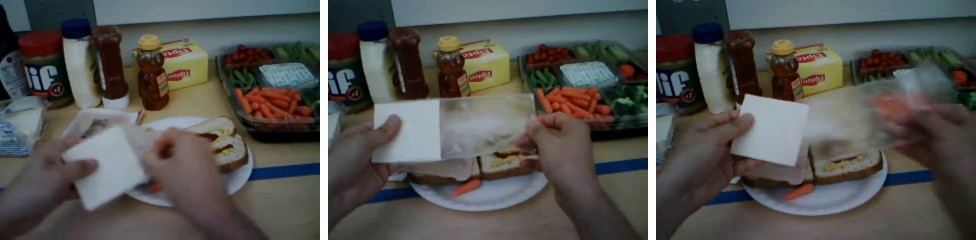}\newline{\scriptsize\textit{GTEA Gaze}\quad Reference: \textbf{open cheese}}\newline{\scriptsize Frozen: \textcolor{wrongred}{make sandwich $\times$}\quad TICK: \textcolor{rightgreen}{open cheese wrapper \checkmark}} \\[4pt]
\end{tabular}
\caption{Egocentric test video (EPIC-KITCHENS-100, GTEA Gaze+, GTEA Gaze). Each row is a separate Qwen3.5-4B trained with unchanged TICK on one unlabeled source. Shown: three of the 12 input frames, the reference, and the answers of the frozen model and of TICK after the shared normalization. In every example all three judges reject the frozen answer and accept TICK\textquotesingle s. Examples are two of six drawn at random (fixed seed) per row from such cases on clips with one reference, chosen for frame clarity; Table~\ref{tab:s_flips} gives how often such flips, and the reverse, occur.}\label{fig:s_qual_ego}\end{figure*}

\begin{figure*}[!t]\centering\footnotesize\setlength{\tabcolsep}{3pt}
\begin{tabular}{@{}p{0.11\textwidth}p{0.435\textwidth}p{0.435\textwidth}@{}}
\textbf{Charades}\newline{\scriptsize clean, exo} & \includegraphics[width=\linewidth,height=1.42cm,keepaspectratio]{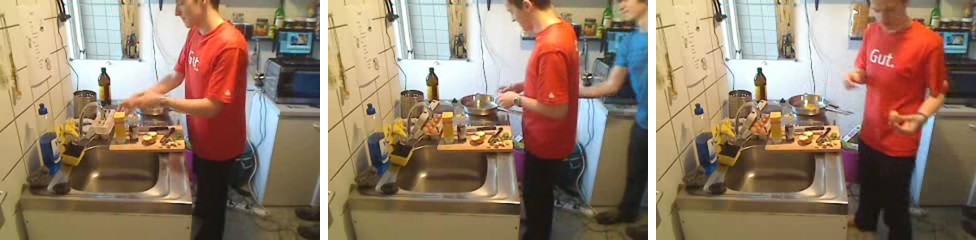}\newline{\scriptsize\textit{Breakfast}\quad Reference: \textbf{crack egg}}\newline{\scriptsize Frozen: \textcolor{wrongred}{cook $\times$}\quad TICK: \textcolor{rightgreen}{crack egg into pan \checkmark}} & \includegraphics[width=\linewidth,height=1.42cm,keepaspectratio]{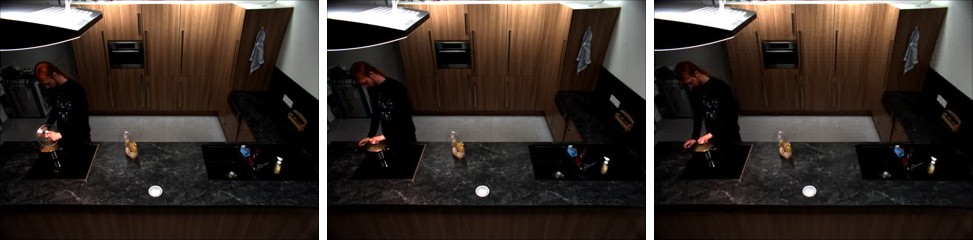}\newline{\scriptsize\textit{MPII Cooking 2}\quad Reference: \textbf{put lid on pot}}\newline{\scriptsize Frozen: \textcolor{wrongred}{stir soup $\times$}\quad TICK: \textcolor{rightgreen}{cover pot with lid \checkmark}} \\[4pt]
\textbf{Charades-Ego}\newline{\scriptsize clean, ego} & \includegraphics[width=\linewidth,height=1.42cm,keepaspectratio]{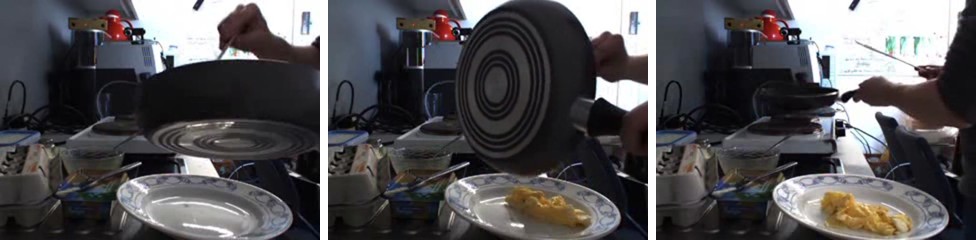}\newline{\scriptsize\textit{Breakfast}\quad Reference: \textbf{put egg onto plate}}\newline{\scriptsize Frozen: \textcolor{wrongred}{pour eggs $\times$}\quad TICK: \textcolor{rightgreen}{plate scrambled eggs \checkmark}} & \includegraphics[width=\linewidth,height=1.42cm,keepaspectratio]{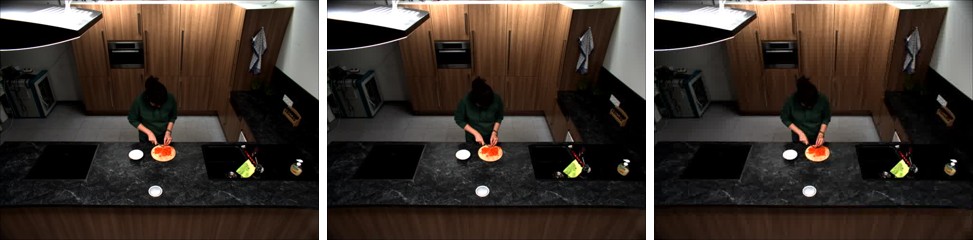}\newline{\scriptsize\textit{MPII Cooking 2}\quad Reference: \textbf{dice carrot}}\newline{\scriptsize Frozen: \textcolor{wrongred}{chop tomato $\times$}\quad TICK: \textcolor{rightgreen}{chop carrot \checkmark}} \\[4pt]
\textbf{ActivityNet}\newline{\scriptsize noisy, exo} & \includegraphics[width=\linewidth,height=1.42cm,keepaspectratio]{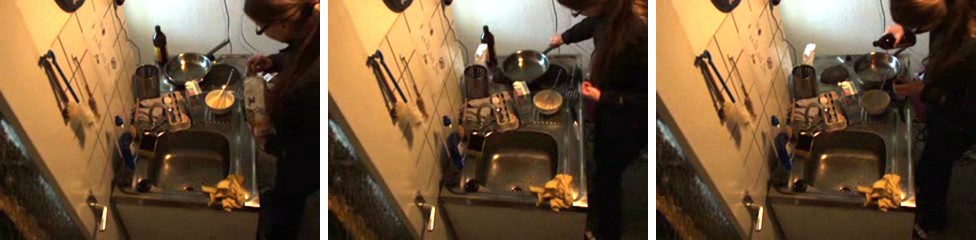}\newline{\scriptsize\textit{Breakfast}\quad Reference: \textbf{pour oil}}\newline{\scriptsize Frozen: \textcolor{wrongred}{cook $\times$}\quad TICK: \textcolor{rightgreen}{pour oil into pan \checkmark}} & \includegraphics[width=\linewidth,height=1.42cm,keepaspectratio]{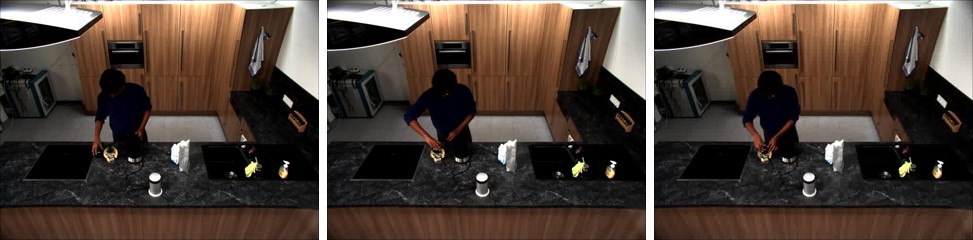}\newline{\scriptsize\textit{MPII Cooking 2}\quad Reference: \textbf{put lid on teapot}}\newline{\scriptsize Frozen: \textcolor{wrongred}{pour water into kettle $\times$}\quad TICK: \textcolor{rightgreen}{close kettle lid \checkmark}} \\[4pt]
\textbf{EgoLife}\newline{\scriptsize noisy, ego} & \includegraphics[width=\linewidth,height=1.42cm,keepaspectratio]{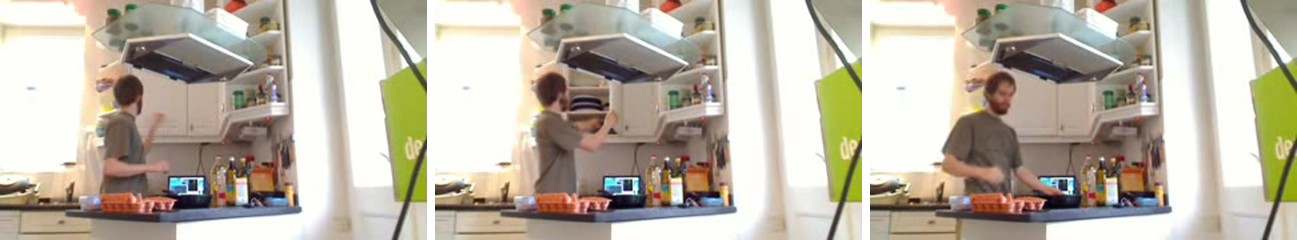}\newline{\scriptsize\textit{Breakfast}\quad Reference: \textbf{take plate}}\newline{\scriptsize Frozen: \textcolor{wrongred}{open cabinet $\times$}\quad TICK: \textcolor{rightgreen}{retrieve plate from cabinet \checkmark}} & \includegraphics[width=\linewidth,height=1.42cm,keepaspectratio]{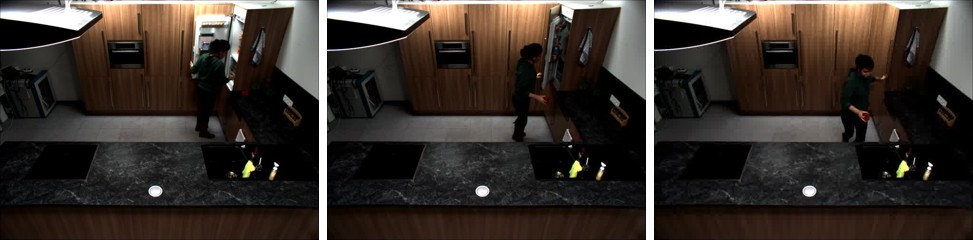}\newline{\scriptsize\textit{MPII Cooking 2}\quad Reference: \textbf{close fridge}}\newline{\scriptsize Frozen: \textcolor{wrongred}{take out apple $\times$}\quad TICK: \textcolor{rightgreen}{close fridge door \checkmark}} \\[4pt]
\end{tabular}
\caption{Exocentric test video (Breakfast, MPII Cooking 2). Each row is a separate Qwen3.5-4B trained with unchanged TICK on one unlabeled source. Shown: three of the 12 input frames, the reference, and the answers of the frozen model and of TICK after the shared normalization. In every example all three judges reject the frozen answer and accept TICK\textquotesingle s. Examples are two of six drawn at random (fixed seed) per row from such cases on clips with one reference, chosen for frame clarity; Table~\ref{tab:s_flips} gives how often such flips, and the reverse, occur.}\label{fig:s_qual_exo}\end{figure*}

\section{Answer fit and wrong-moment analysis}
\label{sec:s_mech}
Table~\ref{tab:s_mech} follows the frozen model, the Focusing checkpoint and TICK through two readouts that use only the official EPIC verb and noun classes. The left part covers the 5,824 short EPIC actions, clips whose reference verb class has a median duration of at most 2\,s. An answer is activity-only when its verb belongs to a long-duration verb class (median above 3\,s) and neither its verb nor its noun matches the reference. Activity-only answers fall from 38.7\% to 14.1\%, mostly during Focusing, and verb--object matches rise from 15.4\% to 26.9\%, with the largest verb gain during Sharpening (32.4\% to 48.6\%). The right part covers all 9,668 EPIC clips and asks where the answer's verb and noun classes occur in the same video: on this segment, on another segment within two annotated steps (near), or further away (far). Answers that match another segment of the same video, the wrong moment, fall from 26.6\% to 19.0\%, and answers that match this segment rise from 20.2\% to 27.2\%.

\section{Qualitative examples}
\label{sec:s_qual}
Figures~\ref{fig:s_qual_ego} and~\ref{fig:s_qual_exo} show answers before and after TICK for every combination of training video (clean or noisy, exocentric or egocentric) and test video (egocentric or exocentric). The frozen model often names the broad activity of the scene (``cook'', ``make sandwich'', ``wash dish'', ``stir food'') or a plausible but wrong object (``slice celery'' for a leek, ``chop tomato'' for a carrot). After TICK, the same backbone names the action and object of the queried moment (``turn off faucet'', ``crack egg into pan'', ``slice leek'', ``close kettle lid''). Table~\ref{tab:s_flips} counts these cases. For every training source and every test dataset, answers that all three judges reject before training and accept after it outnumber the reverse.

\end{document}